\documentclass[10pt,a4paper]{article}
\usepackage{iftex}
  \usepackage[utf8]{inputenc}
  \usepackage[T1]{fontenc}
  \IfFileExists{lmodern.sty}{\usepackage{lmodern}}{}
  \IfFileExists{helvet.sty}{\usepackage[scaled=0.92]{helvet}}{}
  \usepackage{amssymb}
\usepackage[a4paper,left=25mm,right=25mm,top=25mm,bottom=24mm,headheight=14pt,headsep=17pt,footskip=30pt]{geometry}
\usepackage[dvipsnames]{xcolor}
\usepackage{graphicx}
\usepackage{amsmath,booktabs,colortbl,array,tabularx,multirow}
\usepackage{placeins,etoolbox,xspace}
\newcommand{\ReportDisplaySpacing}{%
  \setlength{\abovedisplayskip}{4pt plus 1pt minus 1pt}%
  \setlength{\belowdisplayskip}{4pt plus 1pt minus 1pt}%
  \setlength{\abovedisplayshortskip}{0pt plus 1pt}%
  \setlength{\belowdisplayshortskip}{3pt plus 1pt minus 1pt}}
\ifdef{\AddToHook}{\AddToHook{cmd/normalsize/after}{\ReportDisplaySpacing}}{}
\AtBeginDocument{\ReportDisplaySpacing}
\usepackage{caption,subcaption,wrapfig}
\usepackage{enumitem}
\usepackage{tocloft,fancyhdr,eso-pic,tikz,needspace}
\usetikzlibrary{arrows.meta,positioning,shapes.geometric,calc,fit}
\usepackage{pgfplots}
\pgfplotsset{compat=1.17}
\usepackage[hyphens]{url}
\usepackage[numbers,sort&compress]{natbib}
\usepackage[colorlinks,breaklinks,linktoc=all,bookmarksopen]{hyperref}
\usepackage[capitalize]{cleveref}

\definecolor{ReportInk}{HTML}{261B2C}
\definecolor{ReportGray}{HTML}{645468}
\definecolor{ReportAccent}{HTML}{533382}
\definecolor{ReportRule}{HTML}{CEAD89}
\definecolor{ReportTint}{HTML}{FBF5EE}
\definecolor{ReportGold}{HTML}{E5BD90}
\definecolor{ReportSoftPurple}{HTML}{F3EFFA}
\definecolor{ReportGreenTint}{HTML}{EFF8F2}
\definecolor{ReportGreenInk}{HTML}{1E6B3B}
\colorlet{cvprblue}{ReportAccent}
\hypersetup{linkcolor=ReportAccent,citecolor=ReportAccent,urlcolor=ReportAccent,
  pdftitle={ReconViaGen-Agent: Enhancing Open-Weight VLMs for Editable Scene Reconstruction},
  pdfauthor={Yingbo Xiao, Zhenyu Li, Bin Hu, Liujia Ma, Zhengwentai Sun, Mutian Xu, Yuantao Chen, Jiahao Chang, Xiaoguang Han},
  pdfsubject={Research paper}}

\newcommand{\GenuxLogo}{%
  \begin{tikzpicture}[baseline=(current bounding box.south)]
    \clip[rounded corners=3pt] (0,0) rectangle (108pt,34pt);
    \node[inner sep=0pt,anchor=south west] at (0,0)
       {\includegraphics[width=108pt]{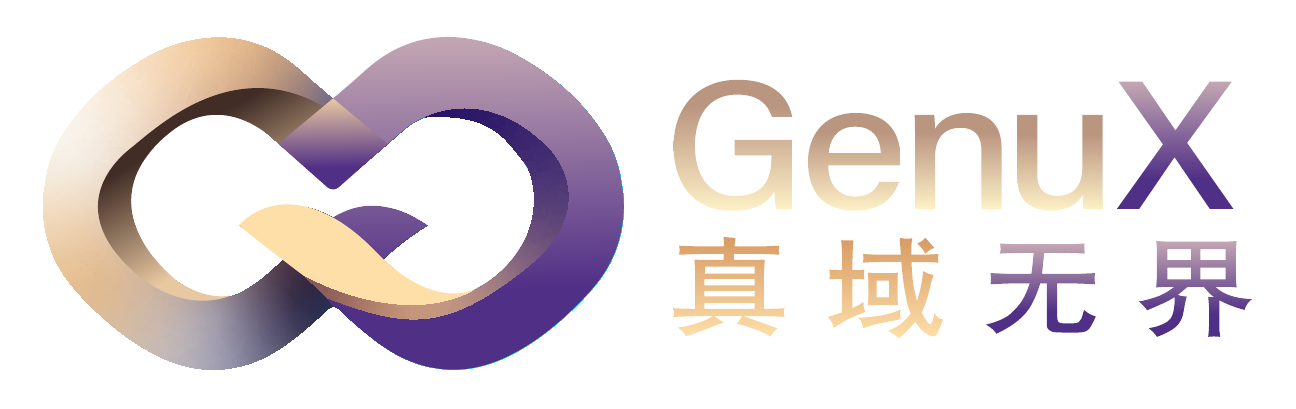}};
  \end{tikzpicture}}
\newcommand{\ReportAccentBar}{\AddToShipoutPictureBG*{%
  \AtPageUpperLeft{\raisebox{-4pt}{%
    \textcolor{ReportAccent}{\rule{.79\paperwidth}{4pt}}%
    \textcolor{ReportGold}{\rule{.21\paperwidth}{4pt}}}}}}
\newcommand{\ReportRuleLine}{\par\noindent{\color{ReportRule}\rule{\linewidth}{.8pt}}\par}

\makeatletter
\renewcommand{\@seccntformat}[1]{\textcolor{ReportAccent}{\csname the#1\endcsname}\hspace{.6em}}
\renewcommand{\section}{\Needspace{5\baselineskip}\@startsection{section}{1}{\z@}
  {-2.0ex \@plus -.4ex}{.9ex}{\sffamily\large\bfseries\color{ReportAccent}}}
\renewcommand{\subsection}{\Needspace{5\baselineskip}\@startsection{subsection}{2}{\z@}
  {-1.65ex \@plus -.4ex}{.65ex}{\sffamily\normalsize\bfseries\color{ReportAccent}}}
\renewcommand{\subsubsection}{\Needspace{5\baselineskip}\@startsection{subsubsection}{3}{\z@}
  {-1.2ex \@plus -.3ex}{.5ex}{\sffamily\normalsize\bfseries\color{ReportInk}}}
\makeatother

\newcommand{\ReportFooter}{\textcolor{ReportRule}{\rule{12pt}{1.2pt}}\enspace
  {\small\textcolor{ReportGray}{\thepage}}\enspace
  \textcolor{ReportRule}{\rule{12pt}{1.2pt}}}
\newcommand{\ReportRunningTitle}{ReconViaGen-Agent: Enhancing Open-Weight VLMs for Editable Scene Reconstruction}
\fancypagestyle{plain}{%
  \fancyhf{}
  \fancyhead[C]{\small\textcolor{ReportInk}{\ReportRunningTitle}}
  \fancyfoot[C]{\ReportFooter}
  }
\fancypagestyle{cover}{%
  \fancyhf{}\fancyfoot[C]{\ReportFooter}
  }
\AtBeginEnvironment{table}{\renewcommand{\arraystretch}{1.13}}

\setlist{itemsep=2pt,topsep=3pt}
\makeatletter
\DeclareRobustCommand\onedot{\futurelet\@let@token\@onedot}
\def\@onedot{\ifx\@let@token.\else.\null\fi\xspace}
\makeatother

\crefname{section}{Sec.}{Secs.}
\crefname{figure}{Fig.}{Figs.}
\crefname{table}{Table}{Tables.}

\makeatletter
\let\inputrows\@@input
\makeatother

\newcommand{\AllCount}{15}

\begin{document}
\ifXeTeX\fi
\pagenumbering{roman}
\thispagestyle{cover}
\ReportAccentBar
\pdfbookmark[0]{ReconViaGen-Agent: Enhancing Open-Weight VLMs for Editable Scene Reconstruction}{cover}
\begingroup
\setlength{\parskip}{3pt}
\vspace*{-29pt}
\noindent\raisebox{-.5\height}{\GenuxLogo}\hfill
  \raisebox{\dimexpr-.5\height-7pt\relax}[0pt][0pt]{%
    \sffamily\small\bfseries\textcolor{ReportAccent}{TECHNICAL REPORT}}\par
\ReportRuleLine
\vspace{6pt}
{\centering
  {\sffamily\bfseries\fontsize{15}{19}\selectfont\color{ReportInk}ReconViaGen-Agent: Enhancing Open-Weight VLMs\\[3pt]for Editable Scene Reconstruction
  \par}
  \vspace{6pt}
  {\normalsize\bfseries\color{ReportInk}
    Yingbo~Xiao$^{1,2,*}$\hspace{0.8em}%
    Zhenyu~Li$^{2,*}$\hspace{0.8em}%
    Bin~Hu$^{3}$\hspace{0.8em}%
    Liujia~Ma$^{2}$\hspace{0.8em}%
    Zhengwentai~Sun$^{2}$\\[2pt]
    Mutian~Xu$^{1}$\hspace{0.8em}%
    Yuantao~Chen$^{1,2}$\hspace{0.8em}%
    Jiahao~Chang$^{2,\dagger}$\hspace{0.8em}%
    Xiaoguang~Han$^{1,2,\dagger}$\par}
  {\small\color{ReportInk}
    $^{1}$GenuX\qquad
    $^{2}$The Chinese University of Hong Kong, Shenzhen\qquad
    $^{3}$Tsinghua University\par}
  {\footnotesize\color{ReportGray}
    $^{*}$Equal contribution\qquad $^{\dagger}$Corresponding authors\par}
}
\vspace{4pt}
\ReportRuleLine
\vspace{6pt}
\begin{minipage}{\linewidth}
\centering
\begingroup
\setlength{\tabcolsep}{0pt}
\renewcommand{\arraystretch}{1.1}
\sffamily\fontsize{8.3}{10.3}\selectfont\bfseries\color{ReportInk}
\begin{tabular}{@{}*{5}{>{\centering\arraybackslash}m{.2\linewidth}}@{}}
\textcolor{ReportGray}{Reference}& \multicolumn{2}{c}{\textcolor{ReportAccent}{DeepSeek-V4.1-Flash~1214}} &
\multicolumn{2}{c}{\textcolor{ReportAccent}{Mistral 5 Flash}}\\[-2pt]
\cmidrule(r{3pt}){1-1}\cmidrule(lr{3pt}){2-3}\cmidrule(l{3pt}){4-5}\addlinespace[2pt]
Held-out RGB & w/o~Ours &
\textcolor{ReportGreenInk}{w/~Ours} &
w/o~Ours & \textcolor{ReportGreenInk}{w/~Ours}\\
\end{tabular}\par
\vspace{3pt}
\includegraphics[width=\linewidth]{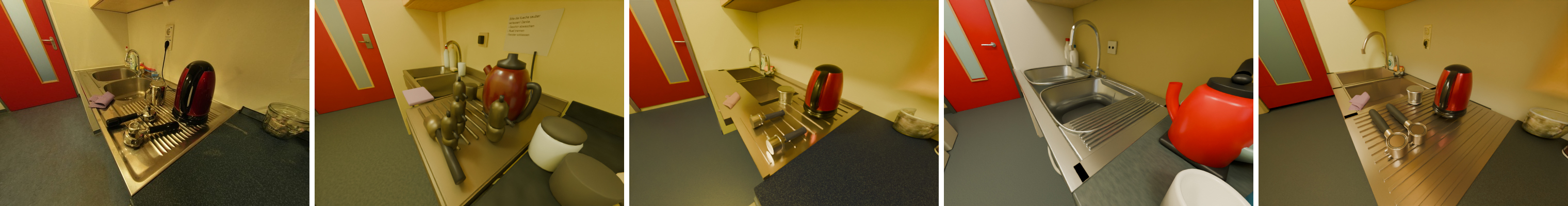}\par
\vspace{1.6pt}
\includegraphics[width=\linewidth]{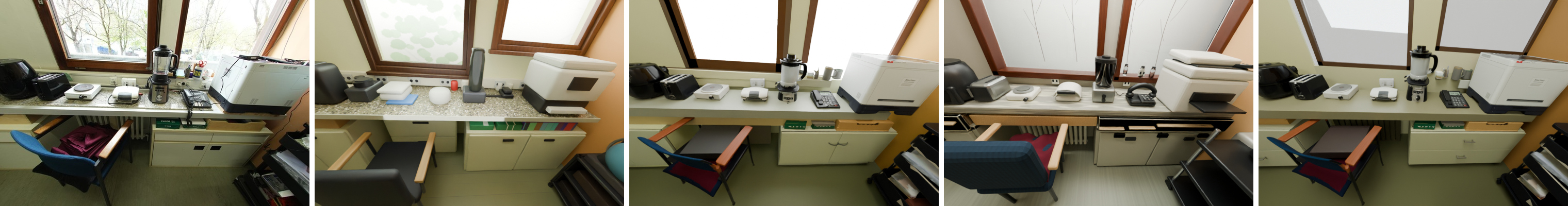}\par
\vspace{1.6pt}
\includegraphics[width=\linewidth]{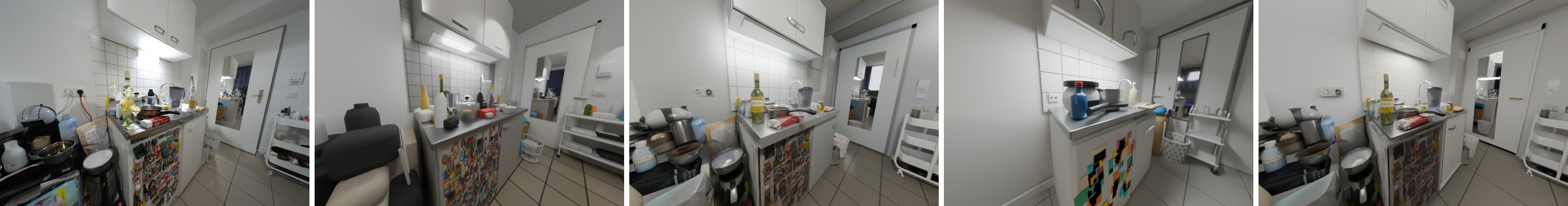}\par
\vspace{4pt}
\begin{tabular}{@{}*{5}{>{\centering\arraybackslash}m{.2\linewidth}}@{}}
PSNR $\uparrow$ & 16.41\,dB & \textcolor{ReportGreenInk}{17.51\,dB} & 13.93\,dB & \textcolor{ReportGreenInk}{16.99\,dB}\\
D@5\,cm $\uparrow$ & 75.1\% & \textcolor{ReportGreenInk}{87.5\%} & 64.2\% & \textcolor{ReportGreenInk}{85.7\%}\\
\end{tabular}
\endgroup
\captionsetup{hypcap=false}
\captionof{figure}{\textbf{Scene reconstruction with and without ReconViaGen-Agent.} Each row shows one room from the same held-out viewpoint. The VLM either codes the whole scene on its own (\emph{w/o~Ours}) or builds it with our aligned objects and coding skill (\emph{w/~Ours}). Scores are computed on all held-out views and averaged over the three rooms. D@5\,cm is the percentage of pixels with a depth error within 5\,cm.}\label{fig:teaser}
\end{minipage}

\vspace{5pt}
\noindent
\begin{tikzpicture}
\node[draw=ReportRule,fill=ReportTint,rounded corners=5pt,line width=.8pt,
  inner xsep=10pt,inner ysep=6pt,text width=\dimexpr\linewidth-21pt,align=justify] {%
  {\sffamily\large\bfseries\color{ReportInk}Abstract}\par\smallskip
  \small

Coding agents can reconstruct an indoor scene as an executable program, in which every object, material and light remains editable. However, open-weight vision-language models (VLMs) still trail closed models in geometric accuracy. Coding every object from scratch makes the task harder, because rigid free-form objects are difficult to express in code and take many render-and-compare edits to approximate. We argue that such objects should be generated by a dedicated 3D model, so that the VLM can focus on the room structure, objects with moving parts, materials and lighting. Based on this insight, we introduce \textbf{ReconViaGen-Agent}, a framework that improves the scene reconstruction capability of open-weight VLMs without changing their weights. To learn accurate object placement in real scenes, we construct \texttt{ReconSceneNet}, which pairs real RGB-D observations with complete meshes and geometrically verified poses for 61,062 object instances from over 1,000 indoor scenes. We use it to fine-tune the pose branch of \textbf{ReconViaGen-Occ}, an object model that generates posed meshes from RGB-D views and achieves state-of-the-art surface accuracy on SCANnotate++ and ADT Static. Geometric alignment then refines the mesh poses against the input views, and a coding agent builds the rest of the scene around the aligned meshes with per-object error feedback. On ScanNet++ rooms, ReconViaGen-Agent improves the rendering quality and depth accuracy of both DeepSeek-V4.1-Flash and Mistral~5~Flash.\par

};
\end{tikzpicture}
\par\endgroup

\clearpage
\begingroup
\fancyfoot{}
\pdfbookmark[0]{Contents}{contents}
{\small\tableofcontents}
\clearpage
\endgroup

\pagenumbering{arabic}
\setcounter{page}{1}

\section{Introduction}\label{sec:intro}

Reconstructing an indoor scene as an executable program turns a static capture into an editable environment, in which each object, material and light can be changed individually. Such environments are increasingly needed for simulation and robot learning~\cite{real2worlds2real2026,kim2026molmospaces}. Recent coding agents pursue this goal by writing Blender code from images, rendering the scene and revising the code~\cite{yin2026viga,scenewright2026}. Open-weight vision-language models (VLMs)~\cite{deepseek2026v41flash} are an attractive basis for these agents because they do not depend on a closed API. However, they still trail closed models such as GPT-6.3~Astra~\cite{openai2026gpt6astra} in geometric accuracy. As shown in Fig.~\ref{fig:teaser}, the objects they create are recognizable, but often misplaced or wrongly scaled.

Existing approaches address this limitation only in part. Most coding agents improve their results through render-and-inspect loops~\cite{yin2026viga,xu2026aha3d} or reusable skills~\cite{scenewright2026}, but still rely on the VLM to write the objects in the scene. Code is well suited to room structure and to objects with moving parts, since a cabinet can be expressed as a body, doors and hinges that remain separately controllable~\cite{wang2026scenecode,zhang2026usdcraft}. It is poorly suited to rigid free-form objects such as kettles, whose surfaces have no compact description and can only be approximated through repeated editing. Generative 3D models~\cite{chen2026sam3d,zadaianchuk2026recgen,niu2026worldsculpt} have complementary strengths. They recover complete meshes and poses directly, but typically provide neither joints nor an editable program for the surrounding room. LiteReality-Agent~\cite{huang2026literealityagent} combines both, yet it relies on a general-purpose generator and places the generated objects with detected boxes. Accurate object placement in real scenes therefore remains the missing link between generation and code.

\begin{figure}[!t]
\centering
\includegraphics[width=\linewidth]{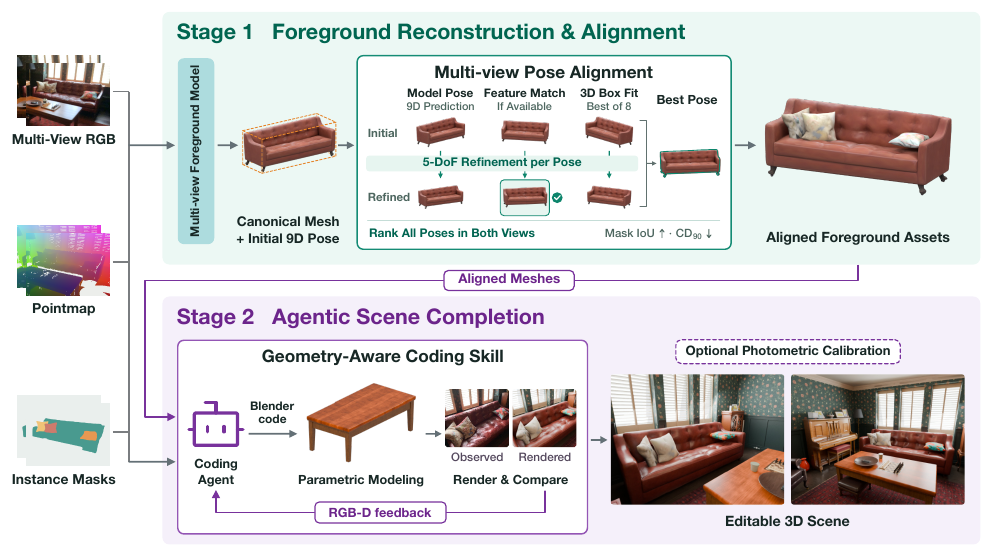}
\caption{\textbf{ReconViaGen-Agent overview.} ReconViaGen-Occ reconstructs objects from calibrated RGB-D views and instance masks. Geometric alignment refines their poses. A coding agent builds the surrounding room and its articulated furniture around the aligned meshes.}
\label{fig:pipeline}
\end{figure}

This observation motivates our core design principle: rigid free-form objects should be generated and placed by a dedicated 3D model trained for real scenes, so that the VLM can focus on the room structure and on objects with moving parts. Following this principle, we propose \textbf{ReconViaGen-Agent} (Fig.~\ref{fig:pipeline}). Given posed RGB-D images and instance masks, our object model \textbf{ReconViaGen-Occ} supplies a complete, posed mesh for each free-form object. Geometric alignment refines the pose of each mesh against the input views. The VLM then imports these meshes and writes code for everything else, including materials and lighting, without any change to its weights. This division poses three challenges: real-world training data for the object model are scarce, each generated mesh must be placed accurately, and the VLM often misjudges dimensions when building the rest of the room.

First, training ReconViaGen-Occ on real scenes requires complete meshes with accurate poses, which real captures rarely provide. RGB-D scans cover only the visible surfaces, so fitting a mesh to them can leave its orientation and scale ambiguous. To address this data bottleneck, we constructed \texttt{ReconSceneNet}, which contains 61,062 distinct object instances with geometrically verified poses from more than 1,000 independent indoor scenes. We align candidate poses to the scans and verify them against annotated boxes and observed surfaces. For ambiguous placements, we also use GPT to review candidate poses offline.

Second, ReconViaGen-Occ must place each mesh accurately in addition to generating a plausible shape. It builds on SAM~3D Objects~\cite{chen2026sam3d}. The generated shape guides mesh decoding and pose prediction. In one pass, the pose branch predicts rotation, translation and per-axis scale from the shape and input views. Surface voxel overlap supervises this 9D pose. After pretraining, we fine-tune the pose branch on \texttt{ReconSceneNet}.

Third, accurate objects alone do not guarantee a coherent scene, since the VLM must still build the surrounding room. We therefore equip the agent with a geometry-aware coding skill that gives the VLM explicit measurements instead of leaving it to judge dimensions by eye. The skill also compares the rendered scene with the input views and ranks objects by their errors, so that the VLM knows what to revise first.

We evaluate ReconViaGen-Agent with DeepSeek-V4.1-Flash~1214 and Mistral~5~Flash on \AllCount{} ScanNet++ rooms~\cite{yeshwanth2023scannetpp}. At matched call limits within each model (Table~\ref{tab:vlm_baselines}), the full system improves held-out PSNR by 2.40 and 3.13\,dB and depth accuracy within 5\,cm (D@5) by 16.30 and 25.22 percentage points, respectively. With our framework, DeepSeek-V4.1-Flash~1214 reaches 16.83\,dB and 84.54\% D@5, close to the 17.11\,dB and 87.74\% achieved by GPT-6.3~Astra with a \$10 budget per room (Table~\ref{tab:paired}). We make three contributions.
\begin{itemize}
\item We introduce \textbf{\texttt{ReconSceneNet}}, a large-scale dataset that pairs real RGB-D tracks with complete meshes and verified poses.
\item We train \textbf{ReconViaGen-Occ}, an object model with iterative shape generation and single-pass 9D pose regression, achieving state-of-the-art surface accuracy on SCANnotate++ and ADT Static.
\item We present \textbf{ReconViaGen-Agent}, an agentic pipeline that combines generated objects with geometry-aware coding and improves the scene reconstruction capability of open-weight VLMs without changing their weights.
\end{itemize}

\section{Related Work}\label{sec:related_work}

\subsection{Programmatic 3D scene modeling}
Programs and structured layouts describe a scene through explicit objects and parameters, which makes it easier to edit, simulate and relight~\cite{deitke2022procthor,raistrick2024infinigenindoors,kim2026molmospaces,real2worlds2real2026}. Layout generators learn furniture arrangements from scene datasets~\cite{paschalidou2021atiss,tang2024diffuscene,lin2024instructscene} or synthesize a scene from a given layout~\cite{yang2024scenecraft}, while more recent methods use large language models to propose or optimize layouts from text~\cite{feng2023layoutgpt,yang2024holodeck,sun2025layoutvlm,wan2026nala,liang2026scenespinner}. Another line of work treats 3D modeling itself as code generation. 3D-GPT, SceneCraft and LL3M write modeling programs from text~\cite{sun2023threedgpt,hu2024scenecraft,lu2025ll3m}, and BlenderAlchemy refines Blender programs with visual feedback~\cite{huang2024blenderalchemy}. Code is especially suitable for articulated objects, whose parts and joints map directly onto program structure. Real2Code and Articulate-Anything predict articulation as code~\cite{mandi2024real2code,le2025articulateanything}, USDCraft writes simulation-ready articulated assets~\cite{zhang2026usdcraft,zhang2026usdcraftv2}, and SceneCode compiles a text prompt into an indoor scene with articulated objects~\cite{wang2026scenecode}. These methods mainly create new scenes or individual assets. In contrast, we reconstruct a specific room, in which every object must match its observed position and size.

\subsection{Agentic scene reconstruction}
Recent coding agents reconstruct scenes from images or videos by writing a program, rendering it and revising it. VIGA interleaves code, rendering and inspection~\cite{yin2026viga}, SEIG refines geometry, materials, composition and lighting in stages~\cite{he2026seig}, and LEGO-Anything and SceneAnything reconstruct scenes from a single image and from video, respectively~\cite{li2026legoanything,xue2026sceneanything}. BlenderGym evaluates VLMs on graphics editing~\cite{gu2025blendergym}, and later benchmarks show that agents can produce valid Blender scenes, but still struggle to recover accurate spatial structure~\cite{fang2026blenderworld,li2026legoanything,scenewright2026}. 3D-CoS and AgentReconArena compare open-weight and closed models on single objects and on real ScanNet++ rooms, respectively~\cite{wang2026threedcos,li2026agentreconarena}. One way to reduce these errors is to improve the harness around the agent. SceneWright and LEGO-Anything improve existing models through reusable skills or plugins without weight updates~\cite{scenewright2026,li2026legoanything}, and AHa-3D tells the agent which objects and frames to inspect and fits object poses and light powers with numerical solvers~\cite{xu2026aha3d}. Our coding skill follows this direction with measurements and per-object error feedback, while a 3D model supplies the free-form objects that are hard to write in code.

Another way is to supply the agent with 3D assets. SceneRig reconstructs object meshes with SAM~3D Objects and corrects their placement through edit-and-validate loops in a simulator~\cite{luo2026scenerig}, Lucida generates an asset for each instance and places it with a learned VLM policy~\cite{qin2026lucida}, and Artisan3D gives agents generated meshes together with tools for geometry, materials and lighting~\cite{fu2026artisan3d}. LiteReality-Agent is the closest to our system~\cite{huang2026literealityagent}. It writes structured and articulated objects as programs, obtains complex static objects from an image-to-3D model, and places them with corrected object boxes from an RGB-D scan. We share this division between code and generation, but differ in how objects are obtained. Instead of a general-purpose generator followed by box-based placement, we fine-tune the pose branch of ReconViaGen-Occ on verified real-world data and refine each predicted pose with geometric alignment. We further study how much the full system helps open-weight VLMs~\cite{deepseek2026v41flash,mistral2026flash}, whose weights remain unchanged.

\subsection{Generative object reconstruction and pose estimation}
Image-to-3D models have progressed from novel view synthesis~\cite{liu2023zero123,kong2024eschernet} and feed-forward reconstruction~\cite{hong2024lrm} to latent diffusion and flow models~\cite{zhang2024clay,xiang2024structured,xiang2025trellis2,zhao2025hunyuan3d} trained on large object collections~\cite{deitke2023objaverse,deitke2023objaversexl}. ReconViaGen further combines generative priors with multi-view reconstruction~\cite{chang2025reconviagen}. These models output an object in a normalized frame, so its pose in the scene remains unknown. Pose estimators can recover it in a separate step, but they typically assume a CAD model or reference images of the object~\cite{labbe2022megapose,wen2023foundationpose,lee2025any6d}.

Recent methods therefore recover shape and placement together. MIDI, CAST, SceneGen and Tetris3D generate multiple objects and their spatial arrangement from a single image~\cite{huang2025midi,yao2025cast,meng2025scenegen,kim2026tetris3d}. SAM~3D Objects and RecGen jointly estimate the shape and pose of each object~\cite{chen2026sam3d,zadaianchuk2026recgen}, MV-SAM3D extends SAM~3D Objects to multiple views without additional training~\cite{li2026mvsam3d}, and CUPID models an object together with the camera pose~\cite{huang2025cupid}. WorldSculpt and GenRecon condition a generative prior on multiple posed views~\cite{niu2026worldsculpt,schmid2026genrecon}, while UniForge3D combines reconstruction and generation for unposed images~\cite{chen2026uniforge3d}. ReconViaGen-Occ builds on SAM~3D Objects, but differs in how the pose is predicted and supervised. It first generates the shape and then regresses the pose of this shape in a single forward pass, following work on single-step fine-tuning of diffusion models~\cite{garcia2025finetuning}. The supervision measures the overlap between the surface voxels of the placed shape and the target, so that rotation, translation and scale are optimized through one geometric objective.

\subsection{Indoor reconstruction and supervision from real captures}
Real RGB-D captures~\cite{dai2017scannet,chang2017matterport3d,straub2019replica,dehghan2021arkitscenes,yeshwanth2023scannetpp,pan2023ariadigitaltwin} and synthetic environments~\cite{fu2021front,roberts2021hypersim,khanna2024hssd,zhong2025internscenes} form the basis of indoor 3D perception. Dense SLAM systems reconstruct scene surfaces using volumetric fusion~\cite{newcombe2011kinectfusion}, neural implicit fields~\cite{zhu2022nice} or 3D Gaussians~\cite{FGO-SLAM++}, but do not separate them into complete, editable objects. SceneScript, Cubify Anything and SpatialLM predict room layouts or object boxes~\cite{avetisyan2024scenescript,lazarow2024cubify,mao2025spatiallm}, leaving individual object shapes unspecified. To obtain interactive replicas, LiteReality, MetaScenes and Digital Cousins replace observed objects with similar assets from a database~\cite{litereality2025,metascenes2025,dai2024acdc}. URDFormer, DRAWER and HoloScene instead reconstruct interactive or articulated environments from images or video~\cite{chen2024urdformer,xia2025drawer,xia2025holoscene}, and DP-Recon uses a generative prior to complete the occluded regions of decomposed scenes~\cite{ni2025dprecon}.

Training a generative model for real scenes additionally requires complete meshes with accurate poses. A real scan covers only the visible surfaces, so existing datasets align CAD models or artist-made shapes to the scan~\cite{scan2cad2019,gumeli2021roca,cadestate2023,ainetter2023scannotate,rao2025scannotatepp,lasa2024}. Manual annotation is expensive, and retrieved models may not match the observed object. Automatic fitting scales better, but the visible surfaces alone can leave the front--back orientation and the scale ambiguous. SAM~3D Objects scales up real-world supervision with a human- and model-in-the-loop pipeline that annotates object shape, texture and pose in natural images~\cite{chen2026sam3d}. \texttt{ReconSceneNet} instead starts from multi-view RGB-D tracks, so the pose of each generated mesh can be refined and then verified against the annotated box and depth measurements, using separate views where available.

\begingroup
\setlength{\parskip}{4pt plus 1pt}
\section{ReconSceneNet Dataset}\label{sec:distillation}
ReconSceneNet pairs real RGB-D observations with complete meshes and geometrically verified poses for \textbf{61,062 distinct object instances} across more than 1,000 independent indoor scenes. We use the accepted poses to fine-tune ReconViaGen-Occ.

\subsection{Calibrated RGB-D tracks}
We link observations of each physical object across calibrated frames~\cite{dehghan2021arkitscenes,lazarow2024cubify}. We retain views in which the object is clearly visible and alternate between fitting and verification views along the track. For tracks with only two views, both views serve both purposes, so the geometric check is in-sample.

Each view $v$ provides an RGB image $I_v$, axial depth $D_v$, an instance map $M_v$, intrinsics $K_v$ and a camera-to-world transform $C_v$. For a pixel $p$ with homogeneous coordinates $\tilde p$, its world position is
\begin{equation}
 X_v(p)=C_v\bigl(D_v(p)K_v^{-1}\tilde p\bigr).
 \label{eq:backproject}
\end{equation}
Pooling the points assigned to the object across fitting views gives its observed surface in meters.

\begin{figure}[!t]
\centering
\begin{minipage}{.61\linewidth}
\centering
{\scriptsize\sffamily\bfseries\color{ReportAccent}\makebox[.24\linewidth]{View 1}\makebox[.24\linewidth]{View 2}\makebox[.24\linewidth]{Top}\makebox[.24\linewidth]{Side}\par}
\vspace{2pt}
\includegraphics[width=\linewidth]{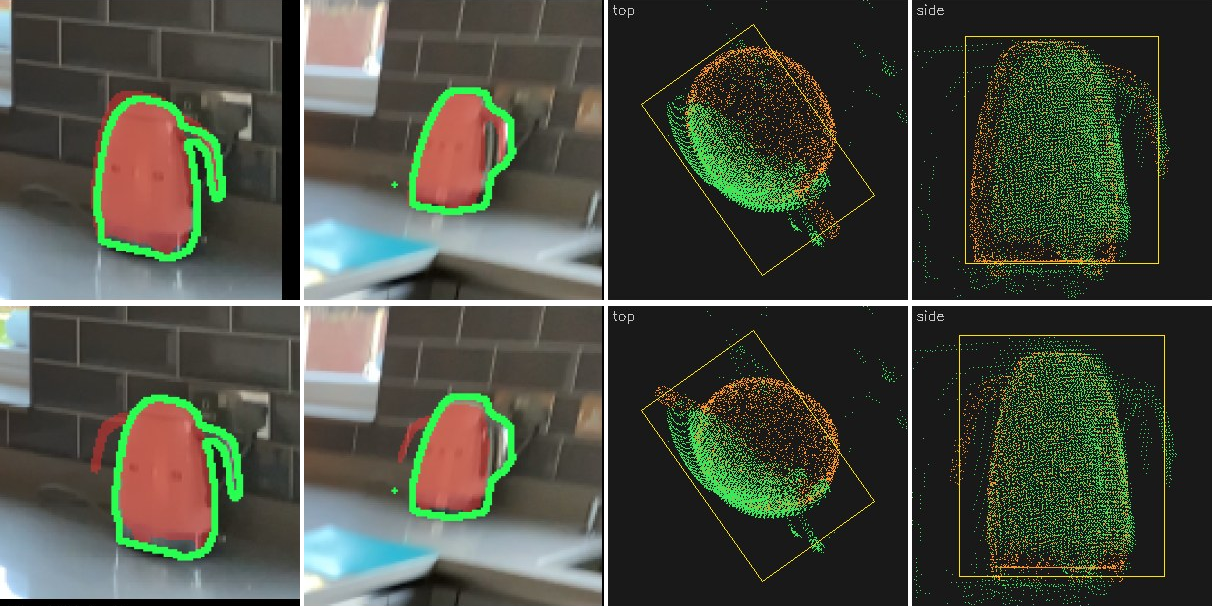}
\end{minipage}\hfill
\begin{minipage}{.36\linewidth}
\small
\textbf{\textcolor{ReportGreenInk}{Selected placement}}\\
The handle projects to the right, inside the observed outline.\\[2pt]
$\mathrm{CD}_{90}=4.46$\,mm\\
Box IoU $=69.83\%$\\[12pt]
\textbf{\textcolor{ReportAccent}{Alternative placement}}\\
The handle projects to the left despite a lower trimmed surface distance.\\[2pt]
$\mathrm{CD}_{90}=3.84$\,mm\\
Box IoU $=57.40\%$
\end{minipage}
\caption{\textbf{A pose ambiguity in a real object track.} Both placements satisfy the geometric thresholds. Green outlines mark the observed silhouette and red shading marks the projected mesh. In the top and side views, orange points sample the mesh, green points come from depth, and yellow lines show the annotated box.}\label{fig:kettle}
\end{figure}

\subsection{Posed meshes from pretrained ReconViaGen-Occ}
We choose two fitting views with a wide baseline and run ReconViaGen-Occ after pose pretraining (Sec.~\ref{sec:pretrain}). It generates a canonical mesh $G$ and estimates its rotation $R$, positive per-axis scales $s$ and translation $t$. For a canonical vertex $x$, the initial placement in world coordinates is
\begin{equation}
 T_0(x)=R\operatorname{diag}(s)x+t,\qquad R\in\mathrm{SO}(3),\quad s\in\mathbb R_{>0}^3,\quad t\in\mathbb R^3.
 \label{eq:metric_world_pose}
\end{equation}
The mesh stays fixed during alignment. Each candidate therefore specifies a different placement of the same generated shape.

\subsection{Refining the initial placement}
The alignment module (Sec.~\ref{sec:alignment}) retains $T_0$ and proposes alternative placements. We lift matches between rendered and observed images into 3D and fit the pose under a gravity constraint. During annotation, we can also use the annotated box to initialize four upright orientations separated by $90^\circ$, each with uniform or per-axis scaling. We refine the proposals against masks and depth in the fitting views, rank them by geometric agreement and retain up to four distinct placements.

\subsection{Geometric verification and visual review}\label{sec:verification}
A lower trimmed surface distance can still favor an incorrect orientation. In Fig.~\ref{fig:kettle}, the body of the kettle accounts for most of its visible surface. Rotating the kettle moves the handle to the opposite side while changing the surface error by less than a millimeter. Both placements pass the geometric checks below. Only one puts the handle on the side visible in the photographs.

\textbf{GPT-assisted pose selection.} For ambiguous cases, we show GPT up to four candidate poses. For each pose, we overlay the mesh and object mask on two input photographs and show top and side views of the mesh, measured points and annotated box. GPT judges orientation, size and support, then returns the preferred candidate's ID and an accept/reject decision. We retain the pose only if it passes both visual review and the geometric checks. This review runs offline during dataset construction.

\textbf{Geometric acceptance criteria.} We require a 3D IoU of at least $0.50$ between the placed mesh's bounding box and the annotated box. We also require the visible-surface distance $\mathrm{CD}_{90}$ to be at most 3\,cm. Let $U$ and $W$ be the rendered and measured surface points from the verification views. For each point in $U$, we compute its distance to the nearest point in $W$. We discard distances above the 90th percentile and denote the remaining mean by $d_{90}(U,W)$. We repeat the operation in the opposite direction and compute
\begin{equation}
 \mathrm{CD}_{90}(U,W)=\tfrac12\bigl[d_{90}(U,W)+d_{90}(W,U)\bigr].
 \label{eq:cd90}
\end{equation}

\textbf{Final annotation.} We store the canonical mesh, its refined world transform and the calibrated track for each accepted object. The transform places the complete mesh in the same metric frame as the input views. The geometric checks constrain the visible surface and the overall extent, while occluded surfaces remain estimates.

\section{Method}\label{sec:overview}
ReconViaGen-Occ is the foreground object model of ReconViaGen-Agent. From calibrated RGB-D views and instance masks, it estimates a canonical mesh $G$ and an initial world transform $T_0$ for each rigid free-form object. The scale and translation needed to align the mesh depend on its canonical dimensions and origin. The pose branch therefore reads both the generated shape latent and the input views (Fig.~\ref{fig:framework}). We use the pretrained model to construct ReconSceneNet and fine-tune the pose branch on these annotations (Table~\ref{tab:training}). At inference, alignment refines the pose against observed surfaces (Sec.~\ref{sec:alignment}).

\begin{figure}[!t]
\centering
\includegraphics[width=\linewidth]{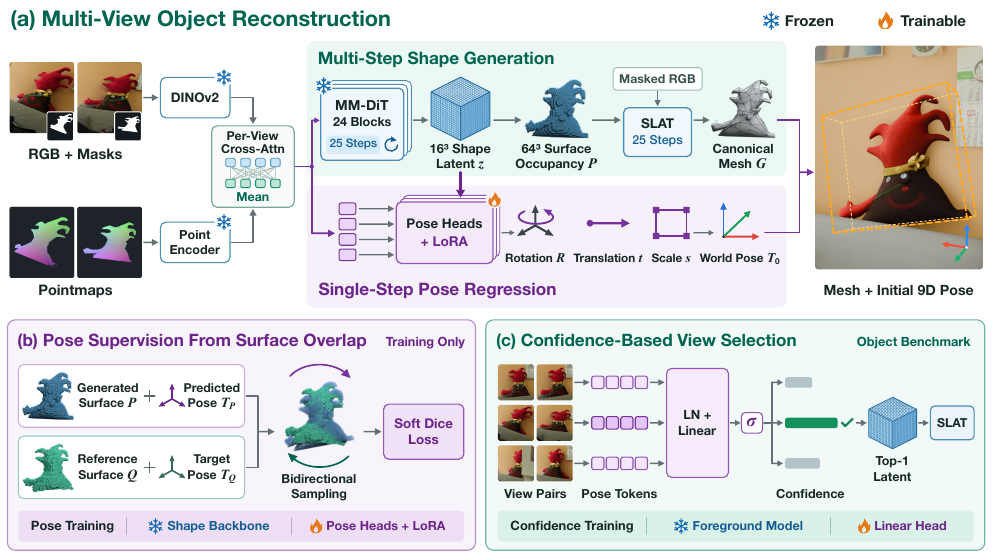}
\caption{\textbf{ReconViaGen-Occ architecture.} The shape latent conditions single-step pose regression. The confidence head ranks view pairs before mesh decoding in the object benchmark. The resulting mesh and pose initialize alignment (Sec.~\ref{sec:alignment}).}\label{fig:framework}
\end{figure}

\subsection{Multi-view object reconstruction}\label{sec:model_arch}
\textbf{View encoding.} We transform the points in Eq.~\eqref{eq:backproject} into the first camera frame, $Y_v=C_0^{-1}X_v$. We compute a shared center $m$ as the coordinate-wise median of valid foreground points across views. The shared scale $a$ is the median of $\lVert Y_v-m\rVert_\infty$ over all valid points, including the background. Applying $(Y_v-m)/a$ to every view preserves the relative positions of the observations.

At inference we encode the full image and an object crop centered on the mask, with side length $1.2$ times its larger dimension. Frozen DINOv2 ViT-L/14 encoders~\cite{oquab2024dinov2} process RGB images and masks at $518\times518$. A convolutional encoder embeds $8\times8$ patches of the normalized pointmap. These features form a sequence $H_v$ of 1,024-dimensional tokens for each view $v$.

For each latent query $h$, the transformer attends to each view separately with shared weights. We average the resulting updates over $V$ views ($V=2$ in training),
\begin{equation}
 A(h)=\frac{1}{V}\sum_{v=1}^{V}\operatorname{CrossAttn}(h,H_v).
 \label{eq:mv}
\end{equation}
Each view thus contributes equally to the update, with its own distribution of attention over image patches.

\textbf{Shape generation.} The frozen shape generator of SAM~3D Objects~\cite{chen2026sam3d} uses a 24-block multimodal diffusion transformer (MM-DiT) with 16 attention heads~\cite{lipman2022flowmatching,peebles2023dit}. In 25 flow steps it generates $4{,}096$ latent vectors on a $16^3$ grid. The completed latent $z$ supports two computations.

\textbf{Mesh generation.} A decoder maps $z$ to a $64^3$ surface occupancy field. At occupied sites, we sample structured latents (SLAT)~\cite{xiang2024structured} in 25 steps conditioned on the masked RGB views~\cite{li2026mvsam3d}. The SLAT mesh decoder produces the canonical mesh $G$.

\textbf{Pose regression.} The pose branch reads $z$ and the same view contexts $H_v$ independently of mesh decoding. We initialize four pose tokens at zero and run one conditional forward pass~\cite{garcia2025finetuning}. The tokens represent rotation, scale, translation and translation scale. We orthogonalize the two vectors of the 6D rotation representation to obtain $R_c$, exponentiate the log-scales to obtain $s_c$, and multiply the predicted translation by the mean scale to obtain $t_c$ in the normalized camera frame. For a canonical vertex $x$, the initial world position is
\begin{equation}
 T_0(x)=C_0\!\left(m+a\left[R_c\operatorname{diag}(s_c)x+t_c\right]\right).
 \label{eq:decode_world}
\end{equation}
This single pass estimates all nine pose parameters. The two 25-step sampling procedures generate shape and surface detail.

\subsection{Pose supervision from surface overlap}\label{sec:supervision}
A generated mesh may differ from the reference in size and canonical orientation. Copying the reference transform would then misalign the two surfaces. We cache the generated latent and surface voxels for each input pair and supervise the pose through the overlap of the two surfaces after placement.

Let $P$ and $Q$ be the generated and target surface fields on their respective $64^3$ grids, and $T_P,T_Q$ their transforms to a common metric coordinate system. For canonical cell centers $u$ of $P$, we map $u$ to metric coordinates and sample $Q$ at $T_Q^{-1}T_P(u)$ by trilinear interpolation. Values outside the grid are zero. If $v_P$ is the physical volume of one cell after scaling, the mass of $P$ and its estimate of the intersection are
\begin{equation}
 M_P=v_P\sum_u P(u),\qquad
 I_{P\to Q}=v_P\sum_u P(u)\,Q\!\left(T_Q^{-1}T_P(u)\right).
 \label{eq:intersection}
\end{equation}
Exchanging the roles of the grids gives $M_Q$ and $I_{Q\to P}$. We average both estimates and cap the result at the smaller mass to bound interpolation errors. The resulting soft Dice loss is
\begin{equation}
 I=\min\!\left\{\tfrac12(I_{P\to Q}+I_{Q\to P}),M_P,M_Q\right\},\qquad
 \mathcal L_{\mathrm{pose}}=1-\frac{2I+\epsilon}{M_P+M_Q+\epsilon}.
 \label{eq:soft_dice}
\end{equation}
We use the target cell volume as the unit of mass and set $\epsilon=1$. Both surface fields are fixed. Gradients reach the transform through the sampling coordinates and cell volumes.

\subsection{Pose pretraining}\label{sec:pretrain}
We pretrain the pose branch to place a generated shape using calibrated observations. Our pretraining data include synthetic scenes from HyperScene~\cite{ma2026objectanchor} and Hypersim~\cite{roberts2021hypersim} and real scans with aligned shapes from LASA~\cite{lasa2024}. We train on view pairs with a target angular separation of at least $15^\circ$. Starting from SAM~3D Objects, we train the pose branch for 40,000 updates. This checkpoint supplies the initial posed meshes in Sec.~\ref{sec:distillation}.

In both stages, the shape generator and shared conditioning layers remain frozen. We update rank-128 LoRA adapters ($\alpha=128$)~\cite{hu2021lora} in the pose branch and the input biases, positional embeddings and output projections of the rotation, scale and translation heads. We use Eq.~\eqref{eq:soft_dice} as the sole pose loss.

We also trained the shape branch in early experiments, but the trained versions did not outperform the original SAM~3D Objects weights, so we keep these weights in the final model. This negative result may come from our training setup and does not show that shape fine-tuning on real scenes is infeasible.

\subsection{Supervised fine-tuning (SFT) with ReconSceneNet}\label{sec:sft}
We initialize the pose branch from the 40,000-step checkpoint and introduce the refined mesh placements from ReconSceneNet (Sec.~\ref{sec:distillation}). We use 51,180 fixed view pairs from 32,000 distinct objects. For each update, we sample 48 view pairs from ReconSceneNet and 48 from the original pretraining mixture. We restart the optimizer and learning-rate schedule and track a new exponential moving average (EMA) of the weights with decay $0.999$. We fine-tune for 20,000 updates.

\begin{table}[!ht]
\centering
\caption{Training the foreground pose branch. Each SFT batch contains equal numbers of view pairs from ReconSceneNet and the pretraining data. Pretraining uses the first 40,000 steps of a 100,000-step learning-rate schedule.}\label{tab:training}
\small
\begin{tabular*}{\linewidth}{@{\extracolsep{\fill}}llrrr@{}}
\toprule
Stage & Initialization & Updates & Peak learning rate & Warmup steps\\
\midrule
Pose pretraining & SAM~3D Objects & 40,000 & $10^{-5}$ & 500\\
Supervised fine-tuning & Pretrained pose model & 20,000 & $3\times10^{-6}$ & 200\\
\bottomrule
\end{tabular*}
\end{table}

\subsection{Confidence-based view selection}\label{sec:confidence}
After SFT, we freeze ReconViaGen-Occ. For each view pair, a 4,097-parameter linear head predicts confidence from the four final pose tokens,
\begin{equation}
 c=\sigma\!\left(w^\top[\operatorname{LN}(h_R),\operatorname{LN}(h_s),
 \operatorname{LN}(h_t),\operatorname{LN}(h_{\Delta t})]+b\right).
 \label{eq:confidence_readout}
\end{equation}

We use the 3D IoU $q$ of the predicted and reference axis-aligned boxes in world coordinates as a soft target and minimize $-q\log c-(1-q)\log(1-c)$ for 3,000 steps (peak learning rate $10^{-3}$, 100 warmup steps, EMA decay $0.995$). For object evaluation, we decode only the highest-scoring pair.

\subsection{ReconViaGen-Agent alignment module}\label{sec:alignment}
ReconViaGen-Occ supplies a complete mesh $G$ and a metric pose $T_0$. Even when the shape is accurate, a small translation error can leave a kettle suspended above a counter. We correct the pose by rendering $T_0(G)$ in the input views and fitting the mesh to the observed silhouettes and depth. The vertices and connectivity of the canonical mesh stay fixed.

\textbf{Inputs and outputs.} During dataset construction, the module retains several plausible placements for further refinement (Sec.~\ref{sec:distillation}). At inference and in the comparison between object models (Sec.~\ref{sec:alignresults}), it returns the single pose with the best geometric score. The following procedure uses only the predicted mesh, calibrated images, instance masks and depth.

\subsubsection{Generating placement hypotheses}\label{sec:fixedalign}
We center a simplified copy of the predicted world mesh on its bounding-box center. Let $B$ restore this center. We keep $B$ as the original placement. The ReconViaGen-Agent alignment module also matches features between rendered and observed images in the two input views. Depth lifts matches into 3D. We alternate matching and fitting for three rounds, restricting rotation updates to the gravity axis.

Partial visibility can leave the back of an object unconstrained. We estimate a box from the 1st and 99th percentiles of the masked 3D points along each world axis. We test four upright rotations spaced $90^\circ$ apart. Each yields two placements centered in the box, one with a uniform scale and one with independent axis scales. We divide the box dimensions by the rotated mesh extents. The median ratio gives the uniform scale. For independent scales we clip each ratio to within a factor of 2.5 of the median.

\subsubsection{Differentiable pose refinement}
We refine the original placement, the correspondence estimate when available and the best of the eight box proposals. For each initialization $A$, we optimize a translation $d$, a yaw offset $\theta$ and a uniform scale factor $e^\ell$ about the placed object's center $o$,
\begin{equation}
 A'(x)=o+d+e^\ell R_z(\theta)(A(x)-o),\qquad |\theta|\leq30^\circ,\quad 0.5\leq e^\ell\leq 2.
 \label{eq:align_transform}
\end{equation}
We run 50 Adam steps per initialization with differentiable rendering and retain the iterate minimizing
\begin{equation}
 \mathcal L_{\rm fit}=1-\mathrm{IoU}_{\rm soft}+0.3\,L_{\rm depth}+L_{\rm surface}+L_{\rm box}.
 \label{eq:align_cost}
\end{equation}
The first term compares rendered silhouettes with instance masks. The next two penalize depth residuals on overlapping pixels and bidirectional distances between visible mesh samples and observed points. We ignore the first 2\,cm and 1\,cm of these errors, respectively. The box term penalizes samples outside the expanded observed box, including occluded surfaces. Appendix~\ref{sec:fitdetail} gives the robust penalties.

\begin{figure}[!t]
\centering
\includegraphics[width=\linewidth]{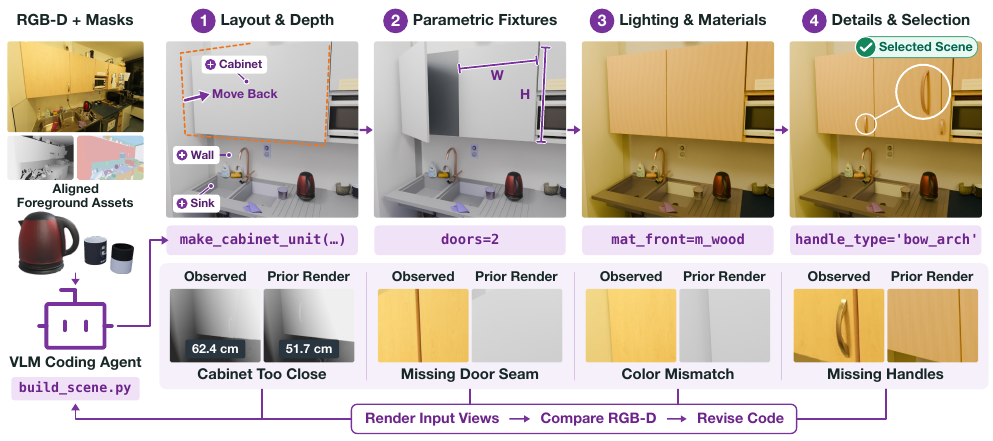}
\caption{\textbf{Coding skill for DeepSeek-V4.1-Flash~1214 and Mistral 5 Flash.} Starting from posed meshes, the agent writes and revises an editable scene. Input views provide geometric and photometric feedback throughout the four stages.}\label{fig:skill}
\end{figure}

\subsubsection{Selecting the final transform}
We render all initial and refined placements into both input views. Using mean binary mask IoU $J$ and the trimmed surface distance in Eq.~\eqref{eq:cd90}, we select
\begin{equation}
 A^\star=\arg\min_A \left[1-J(A)+\frac{\mathrm{CD}_{90}(A)}{0.05\,\mathrm{m}}\right],
 \qquad T^\star=A^\star B^{-1}T_0.
 \label{eq:alignment_ranking}
\end{equation}
The product $A^\star B^{-1}$ maps the initial world mesh to its refined placement. We apply it to the full-resolution mesh, preserving the original prediction if $B$ wins. If a mask is missing or the pooled depth cloud is empty, we keep $T_0$. The procedure uses no reference geometry or annotated boxes.

\par\endgroup
\section{Geometry-Aware Coding Skill}\label{sec:application}
The coding skill gives DeepSeek and Mistral the same four-stage plan (Fig.~\ref{fig:skill}). ReconViaGen-Occ supplies rigid free-form objects as posed meshes. The agent writes Blender code for the room and its articulated furniture, including cabinet bodies, doors and drawers. The agent can revisit earlier stages as it revises the scene. The harness executes the program and returns measurements from input cameras. The skill is designed to work with the posed meshes from ReconViaGen-Occ, so we evaluate the two together as one system. We fix the skill for the paired evaluation and keep the VLM weights unchanged.

\textbf{Preparing the scene.} The agent starts with a Blender scene containing the aligned meshes, a catalog of their instance IDs and metric bounds, and a summary of room dimensions derived from RGB-D observations. Preprocessing simplifies dense meshes and removes fragmented cabinet fronts. The agent uses the measured bounds of the removed fixtures to rebuild each unit once, keeping neighboring objects in place.

\subsection{Room layout and depth correction}
The agent inspects wide views and builds the floor, ceiling, walls, openings and major fixtures. It adds initial lights and saves a baseline scene. To decide what to fix first, the skill ranks observed instances by their contribution to depth errors. For input pixel $p$ in view $v$, let $e_{vp}=\widehat D_v(p)-D_v(p)$. Over valid depth samples $\Omega$ and the subset $\Omega_i$ assigned to instance $i$, the error share is
\begin{equation}
 b_i=\frac{\sum_{(v,p)\in\Omega_i}\mathbf 1[|e_{vp}|>0.05]}
 {\sum_{(v,p)\in\Omega}\mathbf 1[|e_{vp}|>0.05]}.
 \label{eq:depth_share}
\end{equation}
Missing hits count as errors. If all depths agree within 5\,cm, we skip the ranking. The agent checks the signed depth bias and the first surface hit by each ray. If rays aimed at several objects on a shelf hit the same panel, it inspects that panel first. Depth feedback guides the shift from correcting geometry to refining appearance. The agent continues to check geometry during appearance edits.

\subsection{Articulated furniture and built-in fixtures}
The agent measures panel seams, shelf heights and recesses on close-ups with world-coordinate rulers. A parametric constructor builds the cabinet body, door panels and drawer fronts as separate editable parts. Adjacent panels share a frame and fit within the measured opening. For open shelving, the agent counts visible shelves and dividers and leaves the bays open. The counter around a recessed sink is built from four strips along its rim, so that it does not cover the basin. The agent rechecks individual fixtures with large depth errors before refining their materials.

\subsection{Lighting and materials}
The agent next ranks instances by their share of the total squared RGB error. A color shift across many surfaces suggests a lighting error. A discrepancy confined to one cabinet suggests a material edit. The agent adjusts shadow-casting lights, albedo and roughness and checks each revision on the same input views. The skill calls for reverting appearance edits that reduce PSNR or depth accuracy.

\subsection{Hardware details and scene selection}
The agent inspects close-ups for handle type, count and position. A recessed grip leaves the front flush, while a visible bar requires separate geometry. The harness evaluates saved scenes on 12 fixed input cameras and selects the highest-PSNR scene within one percentage point of the best depth accuracy. With geometry fixed, we fit exposure, light white balance and per-material RGB gains on 12 input views. We select the best valid calibration by PSNR on eight other input views. Foreground de-lighting also uses only input views. Held-out views are reserved for final evaluation.

\begin{figure}[!ht]
\centering
\includegraphics[width=.89\linewidth]{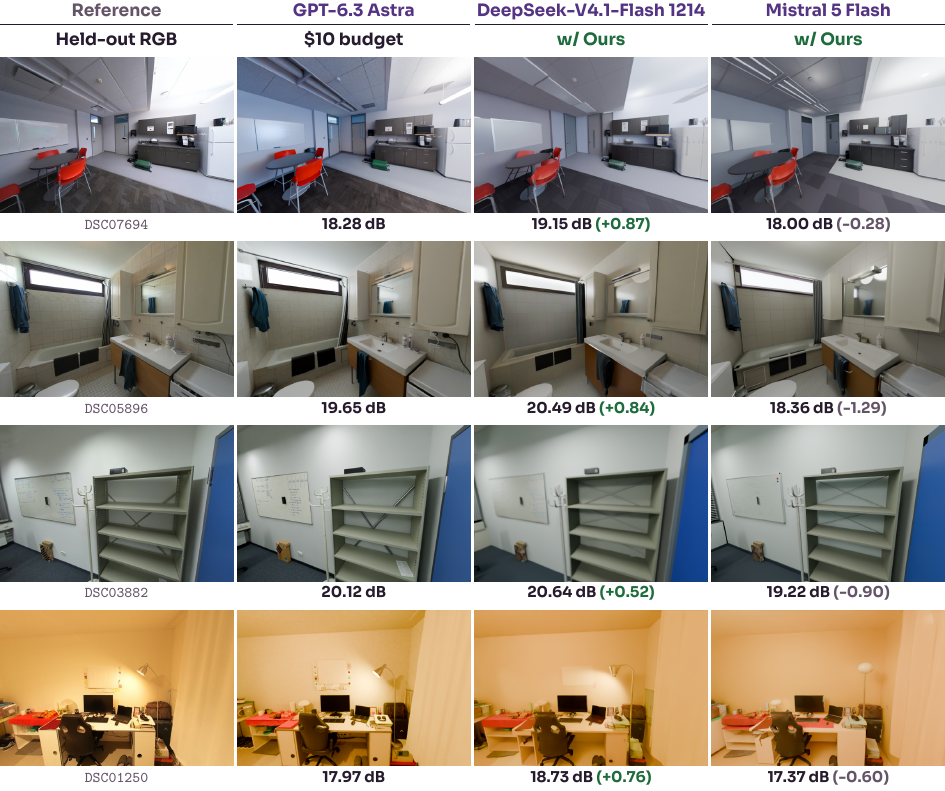}
\caption{\textbf{Comparison with GPT-6.3 Astra.} PSNR (dB) is computed on the same unmasked pixels at $600\times400$ for each selected view. Parentheses show differences from GPT.}
\label{fig:astra-selected}
\end{figure}

\section{Experiments}
\begingroup\setlength{\parskip}{4pt plus 1pt}\label{sec:experiments}

We evaluate object shape and pose (Sec.~\ref{sec:objectresults}) and compare scene reconstruction with and without ReconViaGen-Agent (Sec.~\ref{sec:rooms_eval}). We then examine the effect of the foreground model after alignment and VLM pose selection (Sec.~\ref{sec:analysis}). We did not use any evaluation scenes for training.

\subsection{Object-Level Reconstruction Comparison}
\label{sec:objectresults}
\textbf{Evaluation protocol.} We evaluate all 947 annotated object instances in the 50 SCANnotate++ validation scenes~\cite{ainetter2023scannotate,rao2025scannotatepp} and 265 static objects from 23 Aria Digital Twin (ADT) sequences~\cite{pan2023ariadigitaltwin}. Each predicted mesh is directly compared with its corresponding CAD reference in world coordinates without registering the two surfaces. This evaluation accounts for errors in both shape and pose.

We report surface F-scores at 1, 2 and 5\,cm (F@1, F@2 and F@5), recall at 1\,cm (R@1) and symmetric Chamfer distance (CD). We measure spatial placement with axis-aligned 3D bounding box IoU.
Higher values indicate better performance for all metrics except CD, for which lower values are preferred. All metrics are averaged over objects, with failed predictions assigned zero scores for F-score, recall, and IoU, while CD is computed only over valid predictions (Appendix~\ref{sec:object_eval_details}).

\begin{table}[!hb]
\centering
\caption{Object-level 3D reconstruction in world coordinates. Chamfer distance (CD) is reported in millimeters (mm), and all other metrics in percent (\%). \textbf{Bold} indicates the best result in each column.}

\label{tab:main_3d_accuracy}
\setlength{\tabcolsep}{4.2pt}
\resizebox{\linewidth}{!}{%
\begin{tabular}{l rrrrrr rrrrrr}
\toprule
\multirow{2}{*}{Method} & \multicolumn{6}{c}{SCANnotate++ ($n=947$)} & \multicolumn{6}{c}{ADT Static ($n=265$)} \\
\cmidrule(lr){2-7}\cmidrule(lr){8-13}
& F@1$\uparrow$ & F@2$\uparrow$ & F@5$\uparrow$ & R@1$\uparrow$ & IoU$\uparrow$ & CD$\downarrow$
& F@1$\uparrow$ & F@2$\uparrow$ & F@5$\uparrow$ & R@1$\uparrow$ & IoU$\uparrow$ & CD$\downarrow$ \\
\midrule
SAM~3D Objects & 13.04 & 26.24 & 51.79 & 15.47 & 43.68 & 78.11 & 28.04 & 47.30 & 75.34 & 31.93 & 37.87 & 43.76 \\
MV-SAM3D & 12.93 & 26.03 & 51.28 & 15.40 & 43.30 & 78.70 & 28.50 & 47.56 & 74.75 & 32.46 & 37.82 & 42.88 \\
WorldSculpt + Boxer & 20.30 & 37.84 & 60.68 & 20.50 & 49.76 & 71.43 & 21.82 & 34.07 & 48.55 & 22.53 & 30.16 & 51.44 \\
RecGen & 19.92 & 37.34 & 65.27 & 18.37 & 49.49 & 62.12 & 39.16 & 59.72 & 82.39 & 40.16 & 46.21 & 37.35 \\
\midrule
\rowcolor{ReportSoftPurple}
\textbf{ReconViaGen-Occ} & \textbf{22.69} & \textbf{41.33} & \textbf{67.53} & \textbf{22.81} & \textbf{52.65} & \textbf{57.62} & \textbf{42.96} & \textbf{63.13} & \textbf{83.96} & \textbf{46.14} & \textbf{51.68} & \textbf{33.09} \\
\bottomrule
\end{tabular}}
\end{table}

\textbf{Baselines.} SAM~3D Objects~\cite{chen2026sam3d} uses the first view, MV-SAM3D~\cite{li2026mvsam3d} uses multiple views, and RecGen~\cite{zadaianchuk2026recgen} uses its default view pair. For WorldSculpt~\cite{niu2026worldsculpt}, we use Boxer~\cite{detone2026boxer} to lift OWLv2~\cite{minderer2023owlv2} detections to 3D boxes. ReconViaGen-Occ ranks up to four view pairs by confidence and decodes the highest-scoring pair.

\textbf{Results.} ReconViaGen-Occ leads on all six metrics on both datasets (Table~\ref{tab:main_3d_accuracy}). Across all annotated objects, our F@2 exceeds that of WorldSculpt + Boxer by 3.49 percentage points on SCANnotate++ and that of RecGen by 3.41 points on ADT Static.

\begingroup
\setlength{\parskip}{4pt plus 1pt}
\setlength{\intextsep}{8pt}
\subsection{Scene-Level Reconstruction Comparison}\label{sec:rooms_eval}
\textbf{Evaluation protocol.} We evaluate all methods on the same 297 held-out views from \AllCount{} ScanNet++ scenes~\cite{yeshwanth2023scannetpp} (Table~\ref{tab:ids}). We measure visual fidelity with RGB PSNR and geometry with depth accuracy within 5\,cm (D@5) and mean absolute depth error (L1). We evaluate pixels with valid reference depth. Missing predictions count as errors for D@5 and are excluded from L1. We compute PSNR on the same valid RGB pixels per view and average over views within each scene. All metrics weight scenes equally.

\textbf{Comparison with GPT-6.3 Astra.} Table~\ref{tab:paired} compares our system using DeepSeek-V4.1-Flash~1214~\cite{deepseek2026v41flash} and \mbox{Mistral~5~Flash}~\cite{mistral2026flash} with GPT-6.3~Astra~\cite{openai2026gpt6astra} coding the full scene with a \$10 budget. Figure~\ref{fig:astra-selected} shows four selected views from this comparison.

\textbf{Effect of ReconViaGen-Agent.} Given posed RGB-D views, masks and labels, each VLM can inspect images, execute code and render the scene. It starts from an empty scene \emph{w/o~Ours} or receives aligned meshes, the coding skill and measurement tools \emph{w/~Ours}. Table~\ref{tab:vlm_baselines} matches call limits within each pair (560 for DeepSeek and 400 for Mistral). For both VLMs, \emph{w/~Ours} includes automatic appearance calibration and foreground de-lighting. Figure~\ref{fig:paired-views} compares the two settings from matched viewpoints.

\begin{table}[!t]
\centering
\caption{Mean held-out quality and VLM inference cost per scene on \AllCount{} ScanNet++ scenes.}\label{tab:paired}
\small
\setlength{\tabcolsep}{3pt}
\begin{tabularx}{\linewidth}{@{}Xrrrr@{}}
\toprule
Method & PSNR (dB) $\uparrow$ & D@5 (\%) $\uparrow$ & L1 (cm) $\downarrow$ & Cost (USD) \\
\midrule
GPT-6.3 Astra (\$10 budget) & 17.11 & 87.74 & 5.45 & 9.85\\
\midrule
DeepSeek-V4.1-Flash~1214 w/~Ours & 16.83 & 84.54 & 6.64 & 1.09\\
Mistral~5~Flash w/~Ours & 15.82 & 82.23 & 7.63 & 3.02\\
\bottomrule
\end{tabularx}
\end{table}

\begin{table}[!t]
\centering
\caption{Held-out reconstruction quality and estimated VLM API cost per scene, averaged over \AllCount{} scenes.}\label{tab:vlm_baselines}
\small
\setlength{\tabcolsep}{3pt}
\begin{tabularx}{\linewidth}{@{}lXrrrr@{}}
\toprule
VLM & Setting & PSNR (dB) $\uparrow$ & D@5 (\%) $\uparrow$ & L1 (cm) $\downarrow$ & Cost (USD) \\
\midrule
DeepSeek-V4.1-Flash~1214 & w/o~Ours & 14.43 & 68.24 & 12.81 & 1.18\\
& w/~Ours & \textbf{16.83} & \textbf{84.54} & \textbf{6.64} & 1.09\\
\midrule
Mistral~5~Flash & w/o~Ours & 12.69 & 57.01 & 17.63 & 3.00\\
& w/~Ours & \textbf{15.82} & \textbf{82.23} & \textbf{7.63} & 3.02\\
\bottomrule
\end{tabularx}
\end{table}

\textbf{Inference cost.} Tables~\ref{tab:paired} and~\ref{tab:vlm_baselines} report mean VLM inference cost per scene, excluding mesh generation, rendering and evaluation. We price logged GPT and DeepSeek tokens at the applicable rates. For locally run Mistral, we estimate the API cost assuming 85\% of input tokens are cached. See Appendix~\ref{sec:scene_eval_details} for rates and per-scene results.

\setlength{\intextsep}{6pt}
\textbf{Results.} On these \AllCount{} scenes, ReconViaGen-Agent improves DeepSeek's mean PSNR by 2.40\,dB and Mistral's by 3.13\,dB. Based on the means in Table~\ref{tab:vlm_baselines}, D@5 rises by 16.30 and 25.22 percentage points, respectively. With geometry fixed, calibration and de-lighting together raise mean PSNR by 0.24\,dB for DeepSeek and 0.39\,dB for Mistral.

With our framework, DeepSeek comes within 0.28\,dB in PSNR and 3.20 percentage points in D@5 of GPT-6.3~Astra, at \$1.09 per scene instead of \$9.85 (Table~\ref{tab:paired}).

\par\endgroup
\setlength{\intextsep}{7pt}

\begin{figure}[!t]
\centering
\includegraphics[width=.89\linewidth]{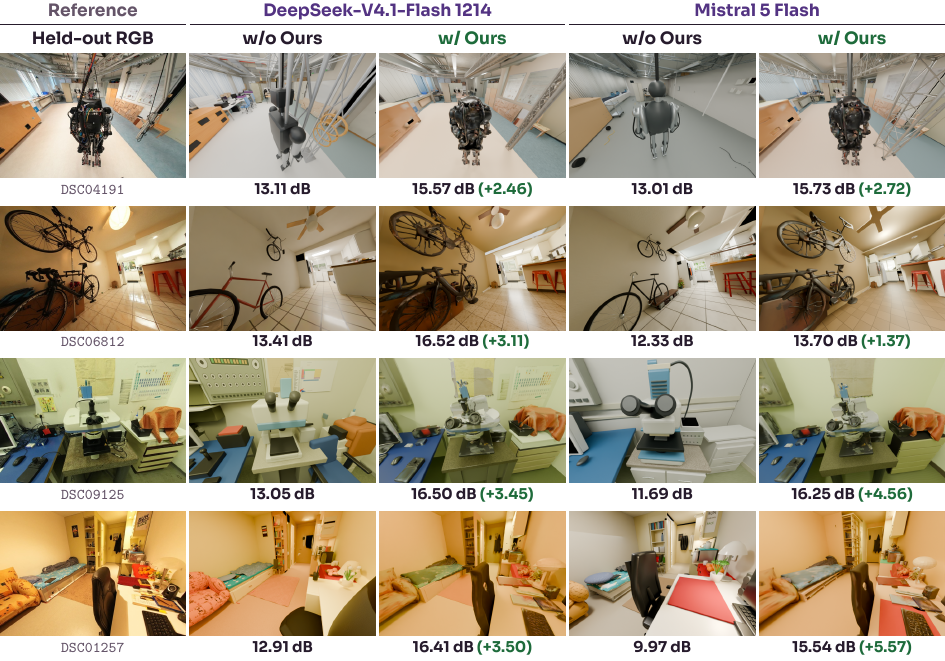}
\caption{\textbf{Scene reconstruction with and without ReconViaGen-Agent.} PSNR (dB) is measured as in Fig.~\ref{fig:astra-selected}. Parentheses show the gain over the same VLM alone for each view.}
\label{fig:paired-views}
\end{figure}

\FloatBarrier
\subsection{Effect of the Foreground Model}\label{sec:analysis}
\subsubsection{Object accuracy before and after geometric alignment}\label{sec:alignresults}
We align each model's meshes to the input RGB-D views with the same module (Sec.~\ref{sec:alignment}).
After alignment, ReconViaGen-Occ leads both datasets in mean F@1 and F@2 (Fig.~\ref{fig:aligned}). The F@2 gains over RecGen are 1.30 percentage points on SCANnotate++ and 2.64 points on ADT Static.
\par\endgroup
\subsubsection{Foreground reconstruction after VLM pose refinement}\label{sec:fgvlm}

\begin{figure}[!t]
\centering
\includegraphics[width=0.965\linewidth]{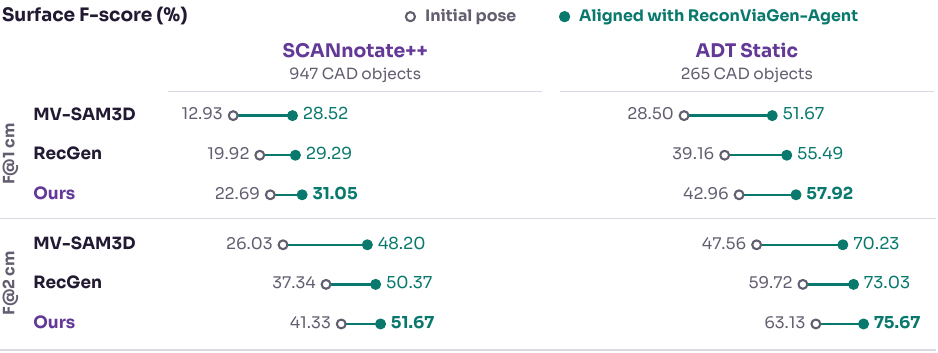}
\caption{\textbf{Object reconstruction before and after geometric alignment.} \emph{Ours} denotes ReconViaGen-Occ. Each line connects scores for the same objects at both stages. Bold values indicate the highest score after alignment.}\label{fig:aligned}
\end{figure}
We selected ten ScanNet++ scenes to examine whether the choice of foreground model still matters after VLM refinement.

\Needspace{4\baselineskip}
We apply the ReconViaGen-Agent alignment module (Sec.~\ref{sec:alignment}) to the predictions of MV-SAM3D, RecGen and ReconViaGen-Occ. For all three models, DeepSeek-V4.1-Flash~1214~\cite{deepseek2026v41flash} keeps or adjusts the pose of each object. The meshes and vertex colors remain fixed throughout refinement.

\begin{table}[!t]
\centering
\caption{Foreground reconstruction on ten ScanNet++ scenes (512 objects, 184 held-out views, 176 with foreground pixels). We average scenes equally. Bold indicates the best mean in each column. See Appendix~\ref{sec:protocol} for the evaluation protocol.}
\label{tab:fg_selector}
\small\setlength{\tabcolsep}{7pt}\renewcommand{\arraystretch}{1.16}
\begin{tabularx}{\linewidth}{@{}Xrrrrrr@{}}
\toprule
& \multicolumn{3}{c}{Alignment only} & \multicolumn{3}{c}{Alignment + DeepSeek} \\
\cmidrule(lr){2-4}\cmidrule(l){5-7}
Model & PSNR (dB)$\uparrow$ & D@5 (\%)$\uparrow$ & L1 (cm)$\downarrow$ & PSNR (dB)$\uparrow$ & D@5 (\%)$\uparrow$ & L1 (cm)$\downarrow$ \\
\midrule
MV-SAM3D & 13.474 & 68.53 & 4.221 & 13.597 & 70.05 & 4.290 \\
RecGen & 13.657 & 71.61 & 4.019 & 13.818 & 72.78 & 3.973 \\
\rowcolor{ReportSoftPurple}
ReconViaGen-Occ & \textbf{13.984} & \textbf{74.27} & \textbf{3.387} & \textbf{14.186} & \textbf{75.84} & \textbf{3.382} \\
\bottomrule
\end{tabularx}
\end{table}
\FloatBarrier
ReconViaGen-Occ retains the highest mean PSNR and D@5 and the lowest mean depth L1 after VLM refinement on these ten scenes (Table~\ref{tab:fg_selector}). DeepSeek improves PSNR and D@5 for all three models. With the same DeepSeek pose refinement applied to both models, ReconViaGen-Occ exceeds RecGen by 0.37\,dB in PSNR and 3.06 percentage points in D@5, with 0.59\,cm lower depth L1.

\FloatBarrier
\section{Conclusion}\label{sec:conclusion}
This report addresses the limited geometric accuracy of open-weight VLMs in scene reconstruction. Our key idea is to let a dedicated 3D model generate and place rigid free-form objects, so that the VLM can focus on the room structure, objects with moving parts, materials and lighting. We realize this idea through three components. \texttt{ReconSceneNet} pairs real RGB-D observations with complete meshes and verified poses. ReconViaGen-Occ uses this supervision to regress the 9D pose of each generated mesh in a single forward pass, and achieves state-of-the-art surface accuracy on SCANnotate++ and ADT Static. ReconViaGen-Agent refines these poses with geometric alignment and gives the VLM a geometry-aware coding skill to build the rest of the room. On \AllCount{} ScanNet++ rooms, it improves the mean PSNR and depth accuracy of both DeepSeek-V4.1-Flash~1214 and Mistral~5~Flash without changing their weights. It also brings DeepSeek-V4.1-Flash~1214 close to GPT-6.3~Astra with a \$10 budget per room, at about one ninth of the VLM inference cost. These results suggest that pairing open-weight VLMs with a dedicated 3D model can close part of the gap to closed models.

Our system still has several limitations. First, it relies on posed RGB-D images and instance masks, so errors in depth or segmentation can affect both the generated objects and the written code. Second, ReconViaGen-Occ inherits its shape generator from SAM~3D Objects, so our real-scene data currently supervise only the pose. Our early attempts to fine-tune the shape branch were not successful, but a better training strategy may still make this work. Finally, we evaluate rendering and depth accuracy, but not physical interaction with the reconstructed scenes. Extending the system to RGB-only captures and evaluating its scenes in robot simulation are important next steps.

\clearpage
\appendix
\begingroup
\setlength{\parskip}{3pt plus 1pt}
\linespread{0.965}\selectfont
\section{Evaluation details}\label{sec:rooms}
\subsection{Scene reconstruction}\label{sec:scene_eval_details}
DeepSeek and Mistral use 12 input cameras for feedback and checkpoint selection (Sec.~\ref{sec:application}). We accept an appearance update if it passes the rendering checks and the drops in input PSNR and D@5 do not exceed 0.02\,dB and 0.20 percentage points, respectively. All methods use the same 297 held-out views, rendered in Cycles at $600\times400$ with 24 samples per pixel and identical camera poses, intrinsics and privacy masks.

\begin{table}[!ht]
\centering
\caption{Held-out results for the \AllCount{} ScanNet++ scenes in Tables~\ref{tab:paired} and~\ref{tab:vlm_baselines}. Each group reports PSNR (dB), D@5 (\%), depth L1 (cm) and VLM inference cost (USD). Bold marks the best value for each quality metric. The last row averages scenes equally.}\label{tab:ids}
\fontsize{6.5pt}{8.2pt}\selectfont
\setlength{\tabcolsep}{0.8pt}
\renewcommand{\arraystretch}{1.22}
\begin{tabular*}{\linewidth}{@{\extracolsep{\fill}}lr*{5}{@{\hspace{4pt}}rrrr}@{}}
\toprule
& & \multicolumn{4}{c}{GPT-6.3 Astra} & \multicolumn{4}{c}{DeepSeek w/o Ours} & \multicolumn{4}{c}{DeepSeek w/ Ours} & \multicolumn{4}{c}{Mistral w/o Ours} & \multicolumn{4}{c}{Mistral w/ Ours}\\
\cmidrule(lr){3-6}\cmidrule(lr){7-10}\cmidrule(lr){11-14}\cmidrule(lr){15-18}\cmidrule(lr){19-22}
Scene & Views & PSNR & D@5 & L1 & USD & PSNR & D@5 & L1 & USD & PSNR & D@5 & L1 & USD & PSNR & D@5 & L1 & USD & PSNR & D@5 & L1 & USD \\
\midrule
\texttt{45b0dac5e3} & 18 & \textbf{20.63} & \textbf{95.45} & \textbf{1.33} & 9.85 & 19.34 & 81.94 & 3.72 & 1.08 & 20.58 & 90.30 & 2.38 & 0.91 & 17.55 & 82.10 & 3.22 & 3.17 & 19.42 & 87.33 & 2.71 & 3.08 \\
\texttt{020312de8d} & 33 & 14.31 & 72.38 & 18.12 & 9.89 & 11.93 & 36.77 & 48.80 & 1.35 & \textbf{14.96} & \textbf{76.16} & \textbf{16.32} & 1.05 & 11.76 & 32.90 & 51.75 & 2.98 & 14.90 & 70.82 & 22.41 & 3.05 \\
\texttt{09c1414f1b} & 27 & \textbf{17.27} & \textbf{88.65} & \textbf{4.59} & 9.87 & 13.81 & 70.44 & 10.51 & 1.07 & 16.40 & 82.72 & 6.85 & 1.38 & 12.85 & 58.88 & 15.92 & 3.01 & 13.42 & 77.48 & 8.23 & 3.11 \\
\texttt{5f99900f09} & 20 & \textbf{18.07} & \textbf{92.75} & \textbf{3.73} & 9.86 & 14.76 & 72.94 & 14.30 & 1.17 & 17.67 & 89.19 & 5.14 & 1.00 & 11.41 & 52.70 & 22.59 & 3.10 & 16.72 & 86.50 & 7.05 & 3.00 \\
\addlinespace[3pt]
\texttt{4c5c60fa76} & 21 & \textbf{15.17} & 86.10 & 4.06 & 9.83 & 12.64 & 70.44 & 8.32 & 0.92 & 14.99 & \textbf{87.83} & \textbf{4.03} & 0.91 & 12.22 & 37.70 & 13.45 & 3.08 & 14.24 & 83.06 & 4.47 & 3.04 \\
\texttt{a29cccc784} & 22 & 17.41 & \textbf{92.61} & \textbf{2.33} & 9.87 & 15.07 & 77.60 & 5.98 & 1.16 & \textbf{18.03} & 87.20 & 3.12 & 1.21 & 11.61 & 68.21 & 9.72 & 2.87 & 16.30 & 84.25 & 4.68 & 3.05 \\
\texttt{25f3b7a318} & 15 & \textbf{17.85} & \textbf{90.75} & \textbf{2.66} & 9.88 & 13.96 & 75.54 & 7.38 & 1.17 & 16.04 & 85.17 & 4.21 & 1.42 & 11.95 & 68.37 & 10.51 & 2.92 & 13.81 & 84.25 & 4.13 & 3.09 \\
\texttt{7b6477cb95} & 16 & \textbf{20.70} & \textbf{95.33} & \textbf{2.07} & 9.86 & 16.79 & 80.87 & 6.08 & 1.18 & 20.39 & 93.35 & 2.77 & 0.96 & 15.16 & 66.59 & 10.10 & 2.88 & 19.81 & 93.25 & 2.81 & 3.03 \\
\texttt{2162a7cf14} & 23 & \textbf{16.59} & \textbf{90.31} & \textbf{4.12} & 9.88 & 14.34 & 74.67 & 8.42 & 1.22 & 16.25 & 85.22 & 5.80 & 0.80 & 13.34 & 65.54 & 10.43 & 2.78 & 16.26 & 85.74 & 5.25 & 3.06 \\
\addlinespace[3pt]
\texttt{f9f95681fd} & 16 & \textbf{18.43} & \textbf{94.67} & \textbf{1.35} & 9.80 & 15.05 & 83.70 & 3.06 & 1.41 & 16.83 & 93.75 & 1.79 & 0.98 & 12.59 & 64.38 & 6.20 & 3.08 & 15.84 & 93.05 & 1.74 & 2.93 \\
\texttt{6115eddb86} & 13 & \textbf{17.52} & \textbf{93.91} & \textbf{1.75} & 9.86 & 12.93 & 69.85 & 6.18 & 1.04 & 15.53 & 89.91 & 3.05 & 0.97 & 11.03 & 41.82 & 17.18 & 2.98 & 14.26 & 81.28 & 4.02 & 3.15 \\
\texttt{724c40236c} & 25 & 13.86 & \textbf{68.22} & \textbf{19.25} & 9.81 & 13.90 & 44.66 & 35.68 & 1.26 & \textbf{14.62} & 64.75 & 25.49 & 0.93 & 11.18 & 47.50 & 45.99 & 3.06 & 14.35 & 65.70 & 26.46 & 2.70 \\
\texttt{0d2ee665be} & 12 & 15.31 & \textbf{85.80} & \textbf{6.53} & 9.85 & 13.20 & 68.73 & 11.03 & 1.10 & \textbf{15.34} & 77.67 & 7.59 & 1.48 & 11.17 & 43.04 & 23.41 & 2.96 & 14.09 & 75.63 & 9.18 & 3.07 \\
\addlinespace[3pt]
\texttt{4422722c49} & 21 & 16.17 & 85.42 & \textbf{4.19} & 9.79 & 14.25 & 66.60 & 9.30 & 1.40 & \textbf{17.58} & \textbf{86.24} & 4.26 & 1.11 & 13.24 & 74.17 & 8.55 & 3.33 & 17.04 & 85.47 & 4.88 & 2.86 \\
\texttt{5942004064} & 15 & \textbf{17.30} & \textbf{83.80} & \textbf{5.65} & 9.85 & 14.51 & 48.86 & 13.44 & 1.18 & 17.25 & 78.70 & 6.82 & 1.26 & 13.34 & 51.29 & 15.42 & 2.84 & 16.86 & 79.65 & 6.48 & 3.01 \\
\midrule
Mean & -- & \textbf{17.11} & \textbf{87.74} & \textbf{5.45} & 9.85 & 14.43 & 68.24 & 12.81 & 1.18 & 16.83 & 84.54 & 6.64 & 1.09 & 12.69 & 57.01 & 17.63 & 3.00 & 15.82 & 82.23 & 7.63 & 3.02 \\
\bottomrule
\end{tabular*}
\end{table}

\textbf{VLM pricing.} Rates in USD per million cached input, uncached input and output tokens are 0.40/8/40 for GPT, 0.003/0.15/0.60 for \href{https://api-docs.deepseek.com/quick_start/pricing}{DeepSeek} off peak and 0.025/0.21/0.60 for \href{https://docs.mistral.ai/models/mistral-5-flash}{Mistral}. DeepSeek rates double on workdays from 09:00 to 12:00 and 14:00 to 18:00 (UTC+8). Usage was logged for 16,794 of 16,800 DeepSeek calls. We estimate API-equivalent costs for locally deployed Mistral with 85\% input caching.

\FloatBarrier
\subsection{Foreground reconstruction}\label{sec:protocol}
We evaluate all models on the same objects in ten ScanNet++ scenes, using identical cameras, masks and a fixed random seed (42). Given input crops, mask overlays and geometric scores, DeepSeek-V4.1-Flash~1214 (\texttt{deepseek-flash}) keeps or adjusts the pose of each object. It can adjust translation alone or jointly adjust translation, yaw and scale.

We compute PSNR within the reference foreground mask at $960\times640$ for each of the 176 views with a nonempty mask and average over views within each scene. Missing predictions render black and count as failures for D@5. We compute depth L1 over valid hits and weight scenes equally.

\subsection{Object evaluation}\label{sec:object_eval_details}
On both datasets, we compute bidirectional nearest-neighbor distances between 15,000 predicted and 15,000 reference surface points in world coordinates. For SCANnotate++, we center each \href{https://github.com/stevenygd/PointFlow}{ShapeNet PC15k} point cloud at the midpoint of its axis-aligned bounding box and divide each coordinate by the corresponding box extent before applying the annotated pose. We estimate these bounds from the 15,000 samples. We sample the ADT reference meshes and all predicted meshes uniformly by surface area. CD averages the two directional mean distances.

\textbf{WorldSculpt + Boxer.} We run OWLv2 at a confidence threshold of 0.25 and use BoxerNet to lift detections to 3D. For each target, we select the best match across views using a minimum 2D box IoU of 0.50 with the bounding box of the target mask. We also use the masks to crop the reconstruction inputs. WorldSculpt + Boxer yields valid meshes for 838 of 947 SCANnotate++ objects and 173 of 265 ADT Static objects. Of the remaining objects, 104 and 88, respectively, lack a matched box, and reconstruction fails for the other 5 and 4. All other methods return valid predictions for every object.

On the 838 SCANnotate++ objects with valid predictions from both pipelines, F@2 is 43.02\% for ReconViaGen-Occ and 42.76\% for WorldSculpt + Boxer. On the corresponding 173 ADT Static objects, F@2 is 60.11\% and 52.20\%, respectively.

For each object, $P_k$ and $R_k$ are the fractions of predicted and reference points, respectively, with a nearest neighbor less than $k$ centimeters away in the other set. We compute $F_k=2P_k R_k/(P_k+R_k)$. We assign zero when both fractions vanish.

\subsection{Alignment objective}\label{sec:fitdetail}
\textbf{Fixed mesh.} We sample 12,000 points on the simplified mesh. For residual $u$, define $\rho(u)=u^2/(1+u^2)$ and $[u]_+=\max(0,u)$. All lengths below are in meters. In Eq.~\eqref{eq:align_cost}, we average $\rho([|\widehat D-D|-0.02]_+/0.05)$ over valid overlapping pixels in each view and then across views. The surface term averages $\rho([d-0.01]_+/0.02)$ for nearest-neighbor distances $d$ in both directions. We update visible faces every 25 steps and nearest neighbors every five. For a box of side lengths $b$, we expand the half-extents to $1.15b/2+0.03$. The box loss averages $\rho(d_{\mathrm{out}}/0.05)$ over surface samples, where $d_{\mathrm{out}}$ is zero inside this expanded box.

\par\endgroup
\FloatBarrier

\FloatBarrier
\renewcommand{\bibsection}{\section*{\refname}\addcontentsline{toc}{section}{\refname}}
{\small
\setlength{\bibsep}{0.8pt}
\bibliographystyle{ieeenat_fullname}
\bibliography{references}

\begin{thebibliography}{100}
\providecommand{\natexlab}[1]{#1}
\providecommand{\url}[1]{\texttt{#1}}
\expandafter\ifx\csname urlstyle\endcsname\relax
  \providecommand{\doi}[1]{doi: #1}\else
  \providecommand{\doi}{doi: \begingroup \urlstyle{rm}\Url}\fi

\bibitem[Ainetter et~al.(2023)Ainetter, Stekovic, Fraundorfer, and Lepetit]{ainetter2023scannotate}
Stefan Ainetter, Sinisa Stekovic, Friedrich Fraundorfer, and Vincent Lepetit.
\newblock {Automatically Annotating Indoor Images with CAD Models via RGB-D Scans}.
\newblock In \emph{Proceedings of the IEEE/CVF Winter Conference on Applications of Computer Vision (WACV)}, pages 3156--3164, 2023.

\bibitem[Avetisyan et~al.(2019)Avetisyan, Dahnert, Dai, Savva, Chang, and Nie{\ss}ner]{scan2cad2019}
Armen Avetisyan, Manuel Dahnert, Angela Dai, Manolis Savva, Angel~X. Chang, and Matthias Nie{\ss}ner.
\newblock {Scan2CAD: Learning CAD Model Alignment in RGB-D Scans}.
\newblock In \emph{Proceedings of the IEEE/CVF Conference on Computer Vision and Pattern Recognition (CVPR)}, pages 2614--2623, 2019.

\bibitem[Avetisyan et~al.(2024)Avetisyan, Xie, Howard-Jenkins, Yang, Aroudj, Patra, Zhang, Frost, Holland, Orme, Engel, Miller, Newcombe, and Balntas]{avetisyan2024scenescript}
Armen Avetisyan, Christopher Xie, Henry Howard-Jenkins, Tsun-Yi Yang, Samir Aroudj, Suvam Patra, Fuyang Zhang, Duncan Frost, Luke Holland, Campbell Orme, Jakob Engel, Edward Miller, Richard Newcombe, and Vasileios Balntas.
\newblock {SceneScript: Reconstructing Scenes with an Autoregressive Structured Language Model}.
\newblock In \emph{Computer Vision -- ECCV 2024}, pages 247--263, 2024.

\bibitem[Baruch et~al.(2021)Baruch, Chen, Dehghan, Dimry, Feigin, Fu, Gebauer, Joffe, Kurz, Schwartz, and Shulman]{dehghan2021arkitscenes}
Gilad Baruch, Zhuoyuan Chen, Afshin Dehghan, Tal Dimry, Yuri Feigin, Peter Fu, Thomas Gebauer, Brandon Joffe, Daniel Kurz, Arik Schwartz, and Elad Shulman.
\newblock {ARKitScenes}: A diverse real-world dataset for 3d indoor scene understanding using mobile {RGB-D} data.
\newblock In \emph{NeurIPS Datasets and Benchmarks Track}, 2021.

\bibitem[Chang et~al.(2017)Chang, Dai, Funkhouser, Halber, Nie{\ss}ner, Savva, Song, Zeng, and Zhang]{chang2017matterport3d}
Angel Chang, Angela Dai, Thomas Funkhouser, Maciej Halber, Matthias Nie{\ss}ner, Manolis Savva, Shuran Song, Andy Zeng, and Yinda Zhang.
\newblock {{Matterport3D}: Learning from {RGB-D} Data in Indoor Environments}.
\newblock In \emph{International Conference on 3D Vision}, pages 667--676, 2017.

\bibitem[Chang et~al.(2025)Chang, Ye, Wu, Chen, Zhang, Luo, Li, Zhi, and Han]{chang2025reconviagen}
Jiahao Chang, Chongjie Ye, Yushuang Wu, Yuantao Chen, Yidan Zhang, Zhongjin Luo, Chenghong Li, Yihao Zhi, and Xiaoguang Han.
\newblock {ReconViaGen: Towards Accurate Multi-view 3D Object Reconstruction via Generation}.
\newblock \emph{arXiv preprint arXiv:2510.23306}, 2025.

\bibitem[Chen et~al.(2026{\natexlab{a}})Chen, Chen, Zheng, Jia, Liu, and Li]{chen2026uniforge3d}
Wenjue Chen, Wenyue Chen, Heliang Zheng, Rongfei Jia, Yuan Liu, and Meng Li.
\newblock {UniForge3D: Joint 3D Reconstruction and Generation in a Shared Anchor-Guided Space}.
\newblock \emph{arXiv preprint arXiv:2610.15357}, 2026{\natexlab{a}}.

\bibitem[Chen et~al.(2026{\natexlab{b}})Chen, Chu, Gleize, Liang, Sax, Tang, Wang, Guo, Hardin, Li, Lin, Liu, Ma, Sagar, Song, Wang, Yang, Zhang, Doll{\'a}r, Gkioxari, Feiszli, and Malik]{chen2026sam3d}
Xingyu Chen, Fu-Jen Chu, Pierre Gleize, Kevin~J. Liang, Alexander Sax, Hao Tang, Weiyao Wang, Michelle Guo, Thibaut Hardin, Xiang Li, Aohan Lin, Jia-Wei Liu, Ziqi Ma, Anushka Sagar, Bowen Song, Xiaodong Wang, Jianing Yang, Bowen Zhang, Piotr Doll{\'a}r, Georgia Gkioxari, Matt Feiszli, and Jitendra Malik.
\newblock {SAM 3D: 3Dfy Anything in Images}.
\newblock In \emph{Proceedings of the IEEE/CVF Conference on Computer Vision and Pattern Recognition (CVPR)}, pages 7220--7232, 2026{\natexlab{b}}.

\bibitem[Chen et~al.(2024)Chen, Walsman, Memmel, Mo, Fang, Vemuri, Wu, Fox, and Gupta]{chen2024urdformer}
Zoey Chen, Aaron Walsman, Marius Memmel, Kaichun Mo, Alex Fang, Karthikeya Vemuri, Alan Wu, Dieter Fox, and Abhishek Gupta.
\newblock {URDFormer: A Pipeline for Constructing Articulated Simulation Environments from Real-World Images}.
\newblock \emph{arXiv preprint arXiv:2405.11656}, 2024.

\bibitem[Dai et~al.(2017)Dai, Chang, Savva, Halber, Funkhouser, and Nie{\ss}ner]{dai2017scannet}
Angela Dai, Angel~X. Chang, Manolis Savva, Maciej Halber, Thomas Funkhouser, and Matthias Nie{\ss}ner.
\newblock {{ScanNet}: Richly-Annotated {3D} Reconstructions of Indoor Scenes}.
\newblock In \emph{Proceedings of the IEEE Conference on Computer Vision and Pattern Recognition}, 2017.

\bibitem[Dai et~al.(2024)Dai, Wong, Jiang, Wang, Gokmen, Zhang, Wu, and Fei-Fei]{dai2024acdc}
Tianyuan Dai, Josiah Wong, Yunfan Jiang, Chen Wang, Cem Gokmen, Ruohan Zhang, Jiajun Wu, and Li Fei-Fei.
\newblock {Automated Creation of Digital Cousins for Robust Policy Learning}.
\newblock \emph{arXiv preprint arXiv:2410.07408}, 2024.

\bibitem[{DeepSeek-AI}(2026)]{deepseek2026v41flash}
{DeepSeek-AI}.
\newblock {DeepSeek-V4.1-Flash-1214: More Autonomy, Less Effort}.
\newblock \url{https://api-docs.deepseek.com/news/news261214/}, 2026.
\newblock Released December 14, 2026. Accessed December 2026.

\bibitem[Deitke et~al.(2022)Deitke, VanderBilt, Herrasti, Weihs, Ehsani, Salvador, Han, Kolve, Kembhavi, and Mottaghi]{deitke2022procthor}
Matt Deitke, Eli VanderBilt, Alvaro Herrasti, Luca Weihs, Kiana Ehsani, Jordi Salvador, Winson Han, Eric Kolve, Aniruddha Kembhavi, and Roozbeh Mottaghi.
\newblock {{ProcTHOR}: Large-Scale Embodied {AI} Using Procedural Generation}.
\newblock In \emph{Advances in Neural Information Processing Systems}, 2022.

\bibitem[Deitke et~al.(2023{\natexlab{a}})Deitke, Liu, Wallingford, Ngo, Michel, Kusupati, Fan, Laforte, Voleti, Gadre, VanderBilt, Kembhavi, Vondrick, Gkioxari, Ehsani, Schmidt, and Farhadi]{deitke2023objaversexl}
Matt Deitke, Ruoshi Liu, Matthew Wallingford, Huong Ngo, Oscar Michel, Aditya Kusupati, Alan Fan, Christian Laforte, Vikram Voleti, Samir~Yitzhak Gadre, Eli VanderBilt, Aniruddha Kembhavi, Carl Vondrick, Georgia Gkioxari, Kiana Ehsani, Ludwig Schmidt, and Ali Farhadi.
\newblock {Objaverse-XL: A Universe of 10M+ 3D Objects}.
\newblock In \emph{Advances in Neural Information Processing Systems}, pages 35799--35813, 2023{\natexlab{a}}.

\bibitem[Deitke et~al.(2023{\natexlab{b}})Deitke, Schwenk, Salvador, Weihs, Michel, VanderBilt, Schmidt, Ehsani, Kembhavi, and Farhadi]{deitke2023objaverse}
Matt Deitke, Dustin Schwenk, Jordi Salvador, Luca Weihs, Oscar Michel, Eli VanderBilt, Ludwig Schmidt, Kiana Ehsani, Aniruddha Kembhavi, and Ali Farhadi.
\newblock {Objaverse: A Universe of Annotated 3D Objects}.
\newblock In \emph{Proceedings of the IEEE/CVF Conference on Computer Vision and Pattern Recognition (CVPR)}, pages 13142--13153, 2023{\natexlab{b}}.

\bibitem[DeTone et~al.(2026)DeTone, Shen, Zhang, Ma, Straub, Newcombe, and Engel]{detone2026boxer}
Daniel DeTone, Tianwei Shen, Fan Zhang, Lingni Ma, Julian Straub, Richard Newcombe, and Jakob Engel.
\newblock {Boxer}: Robust lifting of open-world {2D} bounding boxes to {3D}.
\newblock \emph{arXiv preprint arXiv:2604.05212}, 2026.

\bibitem[Fang et~al.(2026)Fang, Wang, Yu, Fang, Li, Li, Gu, Wei, Zang, Li, Lin, Zhang, Bai, Yang, and Liu]{fang2026blenderworld}
Xinyu Fang, Yuchi Wang, Weihao Yu, Rongyao Fang, Zhaohai Li, Zhixun Li, Tiancheng Gu, Xilin Wei, Yuhang Zang, Hongsheng Li, Dahua Lin, Guofeng Zhang, Shuai Bai, Zhibo Yang, and Dayiheng Liu.
\newblock {BlenderWorld: Benchmarking Visual Agents for 3D Creation from Real-World References}.
\newblock \emph{arXiv preprint arXiv:2610.23986}, 2026.

\bibitem[Feng et~al.(2023)Feng, Zhu, Fu, Jampani, Akula, He, Basu, Wang, and Wang]{feng2023layoutgpt}
Weixi Feng, Wanrong Zhu, Tsu-jui Fu, Varun Jampani, Arjun Akula, Xuehai He, Sugato Basu, Xin~Eric Wang, and William~Yang Wang.
\newblock {LayoutGPT: Compositional Visual Planning and Generation with Large Language Models}.
\newblock In \emph{Advances in Neural Information Processing Systems}, pages 18225--18250. Curran Associates, Inc., 2023.

\bibitem[Fu et~al.(2021)Fu, Cai, Gao, Zhang, Wang, Li, Zeng, Sun, Jia, Zhao, and Zhang]{fu2021front}
Huan Fu, Bowen Cai, Lin Gao, Ling-Xiao Zhang, Jiaming Wang, Cao Li, Qixun Zeng, Chengyue Sun, Rongfei Jia, Binqiang Zhao, and Hao Zhang.
\newblock {3D-FRONT: 3D Furnished Rooms With layOuts and semaNTics}.
\newblock In \emph{Proceedings of the IEEE/CVF International Conference on Computer Vision (ICCV)}, pages 10933--10942, 2021.

\bibitem[Fu et~al.(2026)Fu, Ravikumar, Rathore, Cho, Ramamoorthi, and Chandraker]{fu2026artisan3d}
Yu Fu, Mohana~Kannan Ravikumar, Tanishq~Singh Rathore, Sunghyun Cho, Ravi Ramamoorthi, and Manmohan Chandraker.
\newblock {Artisan3D}: Reconstructing {3D} indoor scenes with agents that disambiguate geometry, materials, and lighting.
\newblock \emph{arXiv preprint arXiv:2612.14445}, 2026.

\bibitem[Garcia et~al.(2025)Garcia, Knaebel, Schmidt, de~Geus, Hermans, and Leibe]{garcia2025finetuning}
Gonzalo~Martin Garcia, Karim Knaebel, Christian Schmidt, Daan de Geus, Alexander Hermans, and Bastian Leibe.
\newblock {Fine-Tuning Image-Conditional Diffusion Models is Easier than You Think}.
\newblock In \emph{Proceedings of the IEEE/CVF Winter Conference on Applications of Computer Vision (WACV)}, 2025.

\bibitem[Gu et~al.(2026)Gu, Chen, Cao, Shen, Sui, Zheng, Xiao, Lu, Xu, Shi, Shi, Zhang, Zhan, Tomizuka, and Wu]{real2worlds2real2026}
Jinzhong Gu, Jiakai Chen, Xinyi Cao, Yan Shen, Hangke Sui, Shutian Zheng, Xiang Xiao, Haoran Lu, Fan Xu, Lu Shi, Daochen Shi, Ruihua Zhang, Wei Zhan, Masayoshi Tomizuka, and Ruihai Wu.
\newblock {Real2Worlds2Real: Scaling Self-Improving Agentic Real2Sim2Real for Robot Manipulation}.
\newblock \emph{arXiv preprint arXiv:2611.31098}, 2026.

\bibitem[Gu et~al.(2025)Gu, Huang, Je, Yang, and Guibas]{gu2025blendergym}
Yunqi Gu, Ian Huang, Jihyeon Je, Guandao Yang, and Leonidas Guibas.
\newblock {BlenderGym: Benchmarking Foundational Model Systems for Graphics Editing}.
\newblock In \emph{Proceedings of the IEEE/CVF Conference on Computer Vision and Pattern Recognition (CVPR)}, pages 18574--18583, 2025.

\bibitem[Gümeli et~al.(2021)Gümeli, Dai, and Nießner]{gumeli2021roca}
Can Gümeli, Angela Dai, and Matthias Nießner.
\newblock {ROCA: Robust CAD Model Retrieval and Alignment from a Single Image}.
\newblock \emph{arXiv preprint arXiv:2112.01988}, 2021.

\bibitem[He et~al.(2026)He, Luo, Ma, and Averbuch-Elor]{he2026seig}
Guangzhao He, Rundong Luo, Wei-Chiu Ma, and Hadar Averbuch-Elor.
\newblock {Thinking in Blender: Staged Executable Inverse Graphics with Vision-Language Models}.
\newblock \emph{arXiv preprint arXiv:2606.02580}, 2026.

\bibitem[Hong et~al.(2023)Hong, Zhang, Gu, Bi, Zhou, Liu, Liu, Sunkavalli, Bui, and Tan]{hong2024lrm}
Yicong Hong, Kai Zhang, Jiuxiang Gu, Sai Bi, Yang Zhou, Difan Liu, Feng Liu, Kalyan Sunkavalli, Trung Bui, and Hao Tan.
\newblock {LRM: Large Reconstruction Model for Single Image to 3D}.
\newblock \emph{arXiv preprint arXiv:2311.04400}, 2023.

\bibitem[Hu et~al.(2022)Hu, Shen, Wallis, Allen-Zhu, Li, Wang, Wang, and Chen]{hu2021lora}
Edward~J. Hu, Yelong Shen, Phillip Wallis, Zeyuan Allen-Zhu, Yuanzhi Li, Shean Wang, Lu Wang, and Weizhu Chen.
\newblock {LoRA: Low-Rank Adaptation of Large Language Models}.
\newblock In \emph{International Conference on Learning Representations}, 2022.

\bibitem[Hu et~al.(2024)Hu, Iscen, Jain, Kipf, Yue, Ross, Schmid, and Fathi]{hu2024scenecraft}
Ziniu Hu, Ahmet Iscen, Aashi Jain, Thomas Kipf, Yisong Yue, David~A. Ross, Cordelia Schmid, and Alireza Fathi.
\newblock {SceneCraft: An LLM Agent for Synthesizing 3D Scene as Blender Code}.
\newblock \emph{arXiv preprint arXiv:2403.01248}, 2024.

\bibitem[Huang et~al.(2025{\natexlab{a}})Huang, Duan, Zhao, Zhao, Ma, and Gao]{huang2025cupid}
Binbin Huang, Haobin Duan, Yiqun Zhao, Zibo Zhao, Yi Ma, and Shenghua Gao.
\newblock {CUPID: Generative 3D Reconstruction via Joint Object and Pose Modeling}.
\newblock \emph{arXiv preprint arXiv:2510.20776}, 2025{\natexlab{a}}.

\bibitem[Huang et~al.(2024{\natexlab{a}})Huang, Yang, and Guibas]{huang2024blenderalchemy}
Ian Huang, Guandao Yang, and Leonidas Guibas.
\newblock {BlenderAlchemy: Editing 3D Graphics with Vision-Language Models}.
\newblock \emph{arXiv preprint arXiv:2404.17672}, 2024{\natexlab{a}}.

\bibitem[Huang et~al.(2024{\natexlab{b}})Huang, Guo, An, Yang, Li, Zou, Liang, Liu, Cao, and Sheng]{huang2025midi}
Zehuan Huang, Yuan-Chen Guo, Xingqiao An, Yunhan Yang, Yangguang Li, Zi-Xin Zou, Ding Liang, Xihui Liu, Yan-Pei Cao, and Lu Sheng.
\newblock {MIDI: Multi-Instance Diffusion for Single Image to 3D Scene Generation}.
\newblock \emph{arXiv preprint arXiv:2412.03558}, 2024{\natexlab{b}}.

\bibitem[Huang et~al.(2025{\natexlab{b}})Huang, Wu, Zhong, Zhao, Nie{\ss}ner, and Lasenby]{litereality2025}
Zhening Huang, Xiaoyang Wu, Fangcheng Zhong, Hengshuang Zhao, Matthias Nie{\ss}ner, and Joan Lasenby.
\newblock {LiteReality: Graphics-Ready 3D Scene Reconstruction from RGB-D Scans}.
\newblock \emph{arXiv preprint arXiv:2507.02861}, 2025{\natexlab{b}}.

\bibitem[Huang et~al.(2026)Huang, Li, Chiu, Lyu, Zhou, Yao, Lasenby, and Wu]{huang2026literealityagent}
Zhening Huang, Yueyan Li, Johnathan Chiu, Xiaoyang Lyu, Matt Zhou, Yuxin Yao, Joan Lasenby, and Shangzhe Wu.
\newblock {LiteReality-Agent: An Agentic System for Interactable 3D Indoor Scene Reconstruction}.
\newblock \emph{arXiv preprint arXiv:2610.01863}, 2026.

\bibitem[Khanna et~al.(2024)Khanna, Mao, Jiang, Haresh, Shacklett, Batra, Clegg, Undersander, Chang, and Savva]{khanna2024hssd}
Mukul Khanna, Yongsen Mao, Hanxiao Jiang, Sanjay Haresh, Brennan Shacklett, Dhruv Batra, Alexander Clegg, Eric Undersander, Angel~X. Chang, and Manolis Savva.
\newblock {Habitat Synthetic Scenes Dataset (HSSD-200): An Analysis of 3D Scene Scale and Realism Tradeoffs for ObjectGoal Navigation}.
\newblock In \emph{Proceedings of the IEEE/CVF Conference on Computer Vision and Pattern Recognition (CVPR)}, pages 16384--16393, 2024.

\bibitem[Kim et~al.(2026{\natexlab{a}})Kim, Jang, Lee, Park, and Kim]{kim2026tetris3d}
Jaeyeong Kim, Jinhyuk Jang, Jongmin Lee, Kyehong Park, and Seungryong Kim.
\newblock {Tetris3D: 3D Scene Generation with Objects That Fit Together}.
\newblock \emph{arXiv preprint arXiv:2610.10539}, 2026{\natexlab{a}}.

\bibitem[Kim et~al.(2026{\natexlab{b}})Kim, Pumacay, Rayyan, Argus, Han, Vanderbilt, Salvador, Deshpande, Hendrix, Jauhri, et~al.]{kim2026molmospaces}
Yejin Kim, Wilbert Pumacay, Omar Rayyan, Max Argus, Winson Han, Eli Vanderbilt, Jordi Salvador, Abhay Deshpande, Rose Hendrix, Snehal Jauhri, et~al.
\newblock {MolmoSpaces: Large-Scale Open Ecosystem for Robot Manipulation and Navigation}.
\newblock In \emph{Proceedings of Robotics: Science and Systems (RSS)}, 2026{\natexlab{b}}.

\bibitem[Kong et~al.(2024)Kong, Liu, Lyu, Taher, Qi, and Davison]{kong2024eschernet}
Xin Kong, Shikun Liu, Xiaoyang Lyu, Marwan Taher, Xiaojuan Qi, and Andrew~J. Davison.
\newblock {EscherNet: A Generative Model for Scalable View Synthesis}.
\newblock In \emph{Proceedings of the IEEE/CVF Conference on Computer Vision and Pattern Recognition (CVPR)}, pages 9503--9513, 2024.

\bibitem[Labbé et~al.(2022)Labbé, Manuelli, Mousavian, Tyree, Birchfield, Tremblay, Carpentier, Aubry, Fox, and Sivic]{labbe2022megapose}
Yann Labbé, Lucas Manuelli, Arsalan Mousavian, Stephen Tyree, Stan Birchfield, Jonathan Tremblay, Justin Carpentier, Mathieu Aubry, Dieter Fox, and Josef Sivic.
\newblock {MegaPose: 6D Pose Estimation of Novel Objects via Render \& Compare}.
\newblock \emph{arXiv preprint arXiv:2212.06870}, 2022.

\bibitem[Lazarow et~al.(2024)Lazarow, Griffiths, Kohavi, Crespo, and Dehghan]{lazarow2024cubify}
Justin Lazarow, David Griffiths, Gefen Kohavi, Francisco Crespo, and Afshin Dehghan.
\newblock Cubify anything: Scaling indoor 3d object detection.
\newblock \emph{arXiv preprint arXiv:2412.04458}, 2024.

\bibitem[Le et~al.(2024)Le, Xie, Liang, Wang, Yang, Ma, Vedder, Krishna, Jayaraman, and Eaton]{le2025articulateanything}
Long Le, Jason Xie, William Liang, Hung-Ju Wang, Yue Yang, Yecheng~Jason Ma, Kyle Vedder, Arjun Krishna, Dinesh Jayaraman, and Eric Eaton.
\newblock {Articulate-Anything: Automatic Modeling of Articulated Objects via a Vision-Language Foundation Model}.
\newblock \emph{arXiv preprint arXiv:2410.13882}, 2024.

\bibitem[Lee et~al.(2025)Lee, Wen, Kang, Kang, Kweon, and Yoon]{lee2025any6d}
Taeyeop Lee, Bowen Wen, Minjun Kang, Gyuree Kang, In~So Kweon, and Kuk-Jin Yoon.
\newblock {Any6D: Model-free 6D Pose Estimation of Novel Objects}.
\newblock \emph{arXiv preprint arXiv:2503.18673}, 2025.

\bibitem[Li et~al.(2026{\natexlab{a}})Li, Wu, Li, Zhou, Zeng, Li, and Zha]{li2026mvsam3d}
Baicheng Li, Dong Wu, Jun Li, Shunkai Zhou, Zecui Zeng, Lusong Li, and Hongbin Zha.
\newblock {MV-SAM3D: Adaptive Multi-View Fusion for Layout-Aware 3D Generation}.
\newblock \emph{arXiv preprint arXiv:2603.11633}, 2026{\natexlab{a}}.

\bibitem[Li et~al.(2026{\natexlab{b}})Li, Erko{\c{c}}, Schwarz, Li, Dai, and Nie{\ss}ner]{li2026agentreconarena}
Haoxuan Li, Ziya Erko{\c{c}}, Sebastian Schwarz, Lei Li, Angela Dai, and Matthias Nie{\ss}ner.
\newblock {AgentReconArena}: Benchmarking {VLM} agents on {3D} reconstruction.
\newblock \emph{arXiv preprint arXiv:2612.15179}, 2026{\natexlab{b}}.

\bibitem[Li et~al.(2026{\natexlab{c}})Li, Shi, Dong, Zhang, Xu, Lee, Chang, Xiang, Pan, and Jiang]{li2026legoanything}
Xirui Li, Peng Shi, Mingwen Dong, Sheng Zhang, Zhuoyan Xu, Dongkyu Lee, Shuaichen Chang, Yi Xiang, Lin Pan, and Jiarong Jiang.
\newblock {LEGO-Anything: Coding Agents for 3D Scene Reconstruction}.
\newblock \emph{arXiv preprint arXiv:2609.36380}, 2026{\natexlab{c}}.

\bibitem[Liang et~al.(2026)Liang, Wu, Fang, Chen, Liu, Zhang, and Tan]{liang2026scenespinner}
Yixun Liang, Qianyi Wu, Chuan Fang, Rui Chen, Jiahang Liu, Jianfeng Zhang, and Ping Tan.
\newblock {Taming {LLMs} for Codematic Indoor Scene Generation}.
\newblock In \emph{European Conference on Computer Vision}, pages 399--417, 2026.

\bibitem[Lin and Mu(2024)]{lin2024instructscene}
Chenguo Lin and Yadong Mu.
\newblock {{InstructScene}: Instruction-Driven {3D} Indoor Scene Synthesis with Semantic Graph Prior}.
\newblock In \emph{International Conference on Learning Representations}, 2024.

\bibitem[Lipman et~al.(2023)Lipman, Chen, Ben-Hamu, Nickel, and Le]{lipman2022flowmatching}
Yaron Lipman, Ricky T.~Q. Chen, Heli Ben-Hamu, Maximilian Nickel, and Matt Le.
\newblock {Flow Matching for Generative Modeling}.
\newblock In \emph{International Conference on Learning Representations (ICLR)}, 2023.

\bibitem[Liu et~al.(2024)Liu, Ye, Nie, He, and Han]{lasa2024}
Haolin Liu, Chongjie Ye, Yinyu Nie, Yingfan He, and Xiaoguang Han.
\newblock {LASA: Instance Reconstruction from Real Scans using A Large-scale Aligned Shape Annotation Dataset}.
\newblock In \emph{Proceedings of the IEEE/CVF Conference on Computer Vision and Pattern Recognition (CVPR)}, pages 20454--20464, 2024.

\bibitem[Liu et~al.(2023)Liu, Wu, Hoorick, Tokmakov, Zakharov, and Vondrick]{liu2023zero123}
Ruoshi Liu, Rundi Wu, Basile~Van Hoorick, Pavel Tokmakov, Sergey Zakharov, and Carl Vondrick.
\newblock {Zero-1-to-3: Zero-shot One Image to 3D Object}.
\newblock \emph{arXiv preprint arXiv:2303.11328}, 2023.

\bibitem[Lu et~al.(2025)Lu, Chen, Dinh, Lang, Holtzman, and Hanocka]{lu2025ll3m}
Sining Lu, Guan Chen, Nam~Anh Dinh, Itai Lang, Ari Holtzman, and Rana Hanocka.
\newblock {LL3M: Large Language 3D Modelers}.
\newblock \emph{arXiv preprint arXiv:2508.08228}, 2025.

\bibitem[Luo et~al.(2026)Luo, Liu, Cao, Tancik, Buch, Stearns, and Xian]{luo2026scenerig}
Rundong Luo, Yunong Liu, Di Cao, Matthew Tancik, Shyamal Buch, Colton Stearns, and Wenqi Xian.
\newblock {SceneRig: An Agentic System for Simulation-Ready 3D Scene Reconstruction from Single Images}.
\newblock \emph{arXiv preprint arXiv:2610.28585}, 2026.

\bibitem[Ma et~al.(2026)Ma, Hao, Xiao, Chen, Xu, and Han]{ma2026objectanchor}
Liujia Ma, Yiming Hao, Jiewen Xiao, Yuantao Chen, Mutian Xu, and Xiaoguang Han.
\newblock {Object Anchor}: Scaling instance-centric generative video rendering.
\newblock \emph{arXiv preprint arXiv:2612.14777}, 2026.

\bibitem[Mandi et~al.(2024)Mandi, Weng, Bauer, and Song]{mandi2024real2code}
Zhao Mandi, Yijia Weng, Dominik Bauer, and Shuran Song.
\newblock {Real2Code: Reconstruct Articulated Objects via Code Generation}.
\newblock \emph{arXiv preprint arXiv:2406.08474}, 2024.

\bibitem[Maninis et~al.(2023)Maninis, Popov, Nie{\ss}ner, and Ferrari]{cadestate2023}
Kevis-Kokitsi Maninis, Stefan Popov, Matthias Nie{\ss}ner, and Vittorio Ferrari.
\newblock {CAD-Estate: Large-scale CAD Model Annotation in RGB Videos}.
\newblock In \emph{Proceedings of the IEEE/CVF International Conference on Computer Vision (ICCV)}, pages 20189--20199, 2023.

\bibitem[Mao et~al.(2025)Mao, Zhong, Fang, Zheng, Tang, Zhu, Tan, and Zhou]{mao2025spatiallm}
Yongsen Mao, Junhao Zhong, Chuan Fang, Jia Zheng, Rui Tang, Hao Zhu, Ping Tan, and Zihan Zhou.
\newblock {SpatialLM: Training Large Language Models for Structured Indoor Modeling}.
\newblock \emph{arXiv preprint arXiv:2506.07491}, 2025.

\bibitem[Meng et~al.(2025)Meng, Wu, Zhang, and Xie]{meng2025scenegen}
Yanxu Meng, Haoning Wu, Ya Zhang, and Weidi Xie.
\newblock {SceneGen: Single-Image 3D Scene Generation in One Feedforward Pass}.
\newblock \emph{arXiv preprint arXiv:2508.15769}, 2025.

\bibitem[Minderer et~al.(2023)Minderer, Gritsenko, and Houlsby]{minderer2023owlv2}
Matthias Minderer, Alexey Gritsenko, and Neil Houlsby.
\newblock Scaling open-vocabulary object detection.
\newblock \emph{arXiv preprint arXiv:2306.09683}, 2023.

\bibitem[{Mistral AI}(2026)]{mistral2026flash}
{Mistral AI}.
\newblock {Mistral 5 Flash}.
\newblock \url{https://docs.mistral.ai/models/mistral-5-flash}, 2026.
\newblock Accessed December 2026.

\bibitem[Newcombe et~al.(2011)Newcombe, Izadi, Hilliges, Molyneaux, Kim, Davison, Kohli, Shotton, Hodges, and Fitzgibbon]{newcombe2011kinectfusion}
Richard~A. Newcombe, Shahram Izadi, Otmar Hilliges, David Molyneaux, David Kim, Andrew~J. Davison, Pushmeet Kohli, Jamie Shotton, Steve Hodges, and Andrew Fitzgibbon.
\newblock {KinectFusion: Real-Time Dense Surface Mapping and Tracking}.
\newblock In \emph{IEEE International Symposium on Mixed and Augmented Reality (ISMAR)}, pages 127--136, 2011.

\bibitem[Ni et~al.(2025)Ni, Liu, Lu, Zhou, Zhu, Chen, and Huang]{ni2025dprecon}
Junfeng Ni, Yu Liu, Ruijie Lu, Zirui Zhou, Song-Chun Zhu, Yixin Chen, and Siyuan Huang.
\newblock {Decompositional Neural Scene Reconstruction with Generative Diffusion Prior}.
\newblock \emph{arXiv preprint arXiv:2503.14830}, 2025.

\bibitem[Niu et~al.(2026)Niu, He, Yu, Fu, Yu, Huang, Zhan, Lan, Ge, Zheng, Zhang, and Wang]{niu2026worldsculpt}
Muyao Niu, Jixuan He, Ruihan Yu, Lian Fu, Yonghao Yu, Zheng-Hui Huang, Yifan Zhan, Fengbo Lan, Yongtao Ge, Yinqiang Zheng, Kaipeng Zhang, and Zhixiang Wang.
\newblock {WorldSculpt}: Generating compositional worlds from grounded videos.
\newblock \emph{arXiv preprint arXiv:2609.05416}, 2026.

\bibitem[{OpenAI}(2026)]{openai2026gpt6astra}
{OpenAI}.
\newblock {GPT-6.3 Astra}.
\newblock \url{https://developers.openai.com/api/docs/models/gpt-6.3-astra}, 2026.
\newblock OpenAI technical documentation.

\bibitem[Oquab et~al.(2024)Oquab, Darcet, Moutakanni, Vo, Szafraniec, Khalidov, Fernandez, Haziza, Massa, El-Nouby, Assran, Ballas, Galuba, Howes, Huang, Li, Misra, Rabbat, Sharma, Synnaeve, Xu, Jegou, Mairal, Labatut, Joulin, and Bojanowski]{oquab2024dinov2}
Maxime Oquab, Timoth{\'e}e Darcet, Th{\'e}o Moutakanni, Huy~V. Vo, Marc Szafraniec, Vasil Khalidov, Pierre Fernandez, Daniel Haziza, Francisco Massa, Alaaeldin El-Nouby, Mahmoud Assran, Nicolas Ballas, Wojciech Galuba, Russell Howes, Po-Yao Huang, Shang-Wen Li, Ishan Misra, Michael Rabbat, Vasu Sharma, Gabriel Synnaeve, Hu Xu, Herv{\'e} Jegou, Julien Mairal, Patrick Labatut, Armand Joulin, and Piotr Bojanowski.
\newblock {DINOv2: Learning Robust Visual Features without Supervision}.
\newblock In \emph{Transactions on Machine Learning Research (TMLR)}, 2024.

\bibitem[Pan et~al.(2023)Pan, Charron, Yang, Peters, Whelan, Kong, Parkhi, Newcombe, and Ren]{pan2023ariadigitaltwin}
Xiaqing Pan, Nicholas Charron, Yongqian Yang, Scott Peters, Thomas Whelan, Chen Kong, Omkar Parkhi, Richard Newcombe, and Yuheng~(Carl) Ren.
\newblock {Aria Digital Twin: A New Benchmark Dataset for Egocentric 3D Machine Perception}.
\newblock In \emph{{Proceedings of the IEEE/CVF International Conference on Computer Vision (ICCV)}}, pages 20133--20143, 2023.

\bibitem[Paschalidou et~al.(2021)Paschalidou, Kar, Shugrina, Kreis, Geiger, and Fidler]{paschalidou2021atiss}
Despoina Paschalidou, Amlan Kar, Maria Shugrina, Karsten Kreis, Andreas Geiger, and Sanja Fidler.
\newblock {ATISS: Autoregressive Transformers for Indoor Scene Synthesis}.
\newblock In \emph{Advances in Neural Information Processing Systems}, pages 12013--12026. Curran Associates, Inc., 2021.

\bibitem[Peebles and Xie(2023)]{peebles2023dit}
William Peebles and Saining Xie.
\newblock {Scalable Diffusion Models with Transformers}.
\newblock In \emph{Proceedings of the IEEE/CVF International Conference on Computer Vision (ICCV)}, pages 4195--4205, 2023.

\bibitem[Qin et~al.(2026)Qin, Wang, Yang, Long, Zhang, Wang, Ye, Zhang, and Li]{qin2026lucida}
Minghan Qin, Yuang Wang, Xiuyu Yang, Yushi Long, Yujian Zhang, Ruihuan Wang, Kai Ye, Yangang Zhang, and Hang Li.
\newblock {Lucida: Parse, Generate, and Place for Composable Real-to-Sim Scene Modeling}.
\newblock \emph{arXiv preprint arXiv:2608.30821}, 2026.

\bibitem[Raistrick et~al.(2024)Raistrick, Mei, Kayan, Yan, Zuo, Han, Wen, Parakh, Alexandropoulos, Lipson, Ma, and Deng]{raistrick2024infinigenindoors}
Alexander Raistrick, Lingjie Mei, Karhan Kayan, David Yan, Yiming Zuo, Beining Han, Hongyu Wen, Meenal Parakh, Stamatis Alexandropoulos, Lahav Lipson, Zeyu Ma, and Jia Deng.
\newblock {Infinigen Indoors: Photorealistic Indoor Scenes using Procedural Generation}.
\newblock In \emph{Proceedings of the IEEE/CVF Conference on Computer Vision and Pattern Recognition (CVPR)}, pages 21783--21794, 2024.

\bibitem[Rao et~al.(2025)Rao, Ainetter, Stekovic, Lepetit, and Fraundorfer]{rao2025scannotatepp}
Yuchen Rao, Stefan Ainetter, Sinisa Stekovic, Vincent Lepetit, and Friedrich Fraundorfer.
\newblock {Leveraging Automatic CAD Annotations for Supervised Learning in 3D Scene Understanding}.
\newblock \emph{arXiv preprint arXiv:2504.13580}, 2025.

\bibitem[Roberts et~al.(2021)Roberts, Ramapuram, Ranjan, Kumar, Bautista, Paczan, Webb, and Susskind]{roberts2021hypersim}
Mike Roberts, Jason Ramapuram, Anurag Ranjan, Atulit Kumar, Miguel~Angel Bautista, Nathan Paczan, Russ Webb, and Joshua~M. Susskind.
\newblock {Hypersim: A Photorealistic Synthetic Dataset for Holistic Indoor Scene Understanding}.
\newblock In \emph{Proceedings of the IEEE/CVF International Conference on Computer Vision (ICCV)}, pages 10912--10922, 2021.

\bibitem[Schmid et~al.(2026)Schmid, von L{\"u}tzow, Hladk{\'y}, Dai, and Nie{\ss}ner]{schmid2026genrecon}
Katharina Schmid, Nicolas von L{\"u}tzow, Jozef Hladk{\'y}, Angela Dai, and Matthias Nie{\ss}ner.
\newblock {GenRecon: Bridging Generative Priors for Multi-View 3D Scene Reconstruction}.
\newblock \emph{arXiv preprint arXiv:2605.23888}, 2026.

\bibitem[Straub et~al.(2019)Straub, Whelan, Ma, Chen, Wijmans, Green, Engel, Mur-Artal, Ren, Verma, Clarkson, Yan, Budge, Yan, Pan, Yon, Zou, Leon, Carter, Briales, Gillingham, Mueggler, Pesqueira, Savva, Batra, Strasdat, De~Nardi, Goesele, Lovegrove, and Newcombe]{straub2019replica}
Julian Straub, Thomas Whelan, Lingni Ma, Yufan Chen, Erik Wijmans, Simon Green, Jakob~J. Engel, Raul Mur-Artal, Carl Ren, Shobhit Verma, Anton Clarkson, Mingfei Yan, Brian Budge, Yajie Yan, Xiaqing Pan, June Yon, Yuyang Zou, Kimberly Leon, Nigel Carter, Jesus Briales, Tyler Gillingham, Elias Mueggler, Luis Pesqueira, Manolis Savva, Dhruv Batra, Hauke~M. Strasdat, Renzo De~Nardi, Michael Goesele, Steven Lovegrove, and Richard Newcombe.
\newblock {The {Replica} Dataset: A Digital Replica of Indoor Spaces}.
\newblock \emph{arXiv preprint arXiv:1906.05797}, 2019.

\bibitem[Sun et~al.(2023)Sun, Han, Deng, Wang, Qin, and Gould]{sun2023threedgpt}
Chunyi Sun, Junlin Han, Weijian Deng, Xinlong Wang, Zishan Qin, and Stephen Gould.
\newblock {3D-GPT: Procedural 3D Modeling with Large Language Models}.
\newblock \emph{arXiv preprint arXiv:2310.12945}, 2023.

\bibitem[Sun et~al.(2024)Sun, Liu, Gu, Lim, Bhat, Tombari, Li, Haber, and Wu]{sun2025layoutvlm}
Fan-Yun Sun, Weiyu Liu, Siyi Gu, Dylan Lim, Goutam Bhat, Federico Tombari, Manling Li, Nick Haber, and Jiajun Wu.
\newblock {LayoutVLM: Differentiable Optimization of 3D Layout via Vision-Language Models}.
\newblock \emph{arXiv preprint arXiv:2412.02193}, 2024.

\bibitem[Tang et~al.(2024)Tang, Nie, Markhasin, Dai, Thies, and Nie{\ss}ner]{tang2024diffuscene}
Jiapeng Tang, Yinyu Nie, Lev Markhasin, Angela Dai, Justus Thies, and Matthias Nie{\ss}ner.
\newblock {{DiffuScene}: Denoising Diffusion Models for Generative Indoor Scene Synthesis}.
\newblock In \emph{Proceedings of the IEEE/CVF Conference on Computer Vision and Pattern Recognition}, pages 20507--20518, 2024.

\bibitem[Wan et~al.(2026)Wan, Mao, Wu, Xie, Xiang, Wang, Zhang, Liu, Dai, and Liu]{wan2026nala}
Cheng Wan, Yongsen Mao, Wenzheng Wu, Yuxuan Xie, Chucheng Xiang, Runze Wang, Xiang Zhang, Zhongyuan Liu, Rushi Dai, and Yuan Liu.
\newblock {{NaLA}: A {3D} Native {LLM} Layout Agent for High-quality {3D} Scene Generation}.
\newblock In \emph{European Conference on Computer Vision}, 2026.

\bibitem[Wang et~al.(2026{\natexlab{a}})Wang, Wang, Li, Yang, Lin, Li, and Cheng]{wang2026scenecode}
Puyi Wang, Yuhao Wang, Linjie Li, Zhengyuan Yang, Kevin~Qinghong Lin, Yangguang Li, and Yu Cheng.
\newblock {SceneCode: Executable World Programs for Editable Indoor Scenes with Articulated Objects}.
\newblock \emph{arXiv preprint arXiv:2605.19587}, 2026{\natexlab{a}}.

\bibitem[Wang et~al.(2026{\natexlab{b}})Wang, Wang, Li, Yang, Lin, and Cheng]{wang2026threedcos}
Yuhao Wang, Puyi Wang, Linjie Li, Zhengyuan Yang, Kevin~Qinghong Lin, and Yu Cheng.
\newblock {3D-CoS}: A new {3D} reconstruction paradigm based on {VLM} code synthesis.
\newblock \emph{arXiv preprint arXiv:2606.10478}, 2026{\natexlab{b}}.

\bibitem[Wen et~al.(2023)Wen, Yang, Kautz, and Birchfield]{wen2023foundationpose}
Bowen Wen, Wei Yang, Jan Kautz, and Stan Birchfield.
\newblock {FoundationPose: Unified 6D Pose Estimation and Tracking of Novel Objects}.
\newblock \emph{arXiv preprint arXiv:2312.08344}, 2023.

\bibitem[Xia et~al.(2025{\natexlab{a}})Xia, Lin, Hsu, Leboutet, Gao, Paulitsch, Ummenhofer, and Wang]{xia2025holoscene}
Hongchi Xia, Chih-Hao Lin, Hao-Yu Hsu, Quentin Leboutet, Katelyn Gao, Michael Paulitsch, Benjamin Ummenhofer, and Shenlong Wang.
\newblock {HoloScene: Simulation-Ready Interactive 3D Worlds from a Single Video}.
\newblock \emph{arXiv preprint arXiv:2510.05560}, 2025{\natexlab{a}}.

\bibitem[Xia et~al.(2025{\natexlab{b}})Xia, Su, Memmel, Jain, Yu, Mbiziwo-Tiapo, Farhadi, Gupta, Wang, and Ma]{xia2025drawer}
Hongchi Xia, Entong Su, Marius Memmel, Arhan Jain, Raymond Yu, Numfor Mbiziwo-Tiapo, Ali Farhadi, Abhishek Gupta, Shenlong Wang, and Wei-Chiu Ma.
\newblock {DRAWER: Digital Reconstruction and Articulation With Environment Realism}.
\newblock \emph{arXiv preprint arXiv:2504.15278}, 2025{\natexlab{b}}.

\bibitem[Xiang et~al.(2024)Xiang, Lv, Xu, Deng, Wang, Zhang, Chen, Tong, and Yang]{xiang2024structured}
Jianfeng Xiang, Zelong Lv, Sicheng Xu, Yu Deng, Ruicheng Wang, Bowen Zhang, Dong Chen, Xin Tong, and Jiaolong Yang.
\newblock {Structured 3D Latents for Scalable and Versatile 3D Generation}.
\newblock \emph{arXiv preprint arXiv:2412.01506}, 2024.

\bibitem[Xiang et~al.(2025)Xiang, Chen, Xu, Wang, Lv, Deng, Zhu, Dong, Zhao, Yuan, and Yang]{xiang2025trellis2}
Jianfeng Xiang, Xiaoxue Chen, Sicheng Xu, Ruicheng Wang, Zelong Lv, Yu Deng, Hongyuan Zhu, Yue Dong, Hao Zhao, Nicholas~Jing Yuan, and Jiaolong Yang.
\newblock {Native and Compact Structured Latents for 3D Generation}.
\newblock \emph{arXiv preprint arXiv:2512.14692}, 2025.

\bibitem[Xu et~al.(2026)Xu, Bian, and Gao]{xu2026aha3d}
Congrong Xu, Siyuan Bian, and Jun Gao.
\newblock {AHa-3D: 3D-Based Feedback and Refinement Loop for Agentic Real2Sim}.
\newblock \emph{arXiv preprint arXiv:2612.15487}, 2026.

\bibitem[Xue et~al.(2026)Xue, Hadadan, Rousselle, Montazeri, Ramamoorthi, and Hasan]{xue2026sceneanything}
Bowen Xue, Saeed Hadadan, Fabrice Rousselle, Zahra Montazeri, Ravi Ramamoorthi, and Milos Hasan.
\newblock {SceneAnything: Agentic Reconstruction of Large-Scale Mesh Scenes from a Single Video}.
\newblock \emph{arXiv preprint arXiv:2611.25340}, 2026.

\bibitem[Yang et~al.(2024{\natexlab{a}})Yang, Man, Chen, and Wang]{yang2024scenecraft}
Xiuyu Yang, Yunze Man, Jun-Kun Chen, and Yu-Xiong Wang.
\newblock {{SceneCraft}: Layout-Guided {3D} Scene Generation}.
\newblock In \emph{Advances in Neural Information Processing Systems}, 2024{\natexlab{a}}.

\bibitem[Yang et~al.(2024{\natexlab{b}})Yang, Sun, Weihs, VanderBilt, Herrasti, Han, Wu, Haber, Krishna, Liu, Callison-Burch, Yatskar, Kembhavi, and Clark]{yang2024holodeck}
Yue Yang, Fan-Yun Sun, Luca Weihs, Eli VanderBilt, Alvaro Herrasti, Winson Han, Jiajun Wu, Nick Haber, Ranjay Krishna, Lingjie Liu, Chris Callison-Burch, Mark Yatskar, Aniruddha Kembhavi, and Christopher Clark.
\newblock {{Holodeck: Language Guided Generation of 3D Embodied AI Environments}}.
\newblock In \emph{Proceedings of the IEEE/CVF Conference on Computer Vision and Pattern Recognition (CVPR)}, pages 16227--16237, 2024{\natexlab{b}}.

\bibitem[Yao et~al.(2025)Yao, Zhang, Yan, Zeng, Zhang, Xu, Yang, Gu, and Yu]{yao2025cast}
Kaixin Yao, Longwen Zhang, Xinhao Yan, Yan Zeng, Qixuan Zhang, Lan Xu, Wei Yang, Jiayuan Gu, and Jingyi Yu.
\newblock {CAST: Component-Aligned 3D Scene Reconstruction from an RGB Image}.
\newblock \emph{arXiv preprint arXiv:2502.12894}, 2025.

\bibitem[Yeshwanth et~al.(2023)Yeshwanth, Liu, Nie{\ss}ner, and Dai]{yeshwanth2023scannetpp}
Chandan Yeshwanth, Yueh-Cheng Liu, Matthias Nie{\ss}ner, and Angela Dai.
\newblock {ScanNet++: A High-Fidelity Dataset of 3D Indoor Scenes}.
\newblock In \emph{Proceedings of the IEEE/CVF International Conference on Computer Vision (ICCV)}, pages 12--22, 2023.

\bibitem[Yin et~al.(2026)Yin, Ge, Wang, Wang, Li, Black, Darrell, Kanazawa, and Feng]{yin2026viga}
Shaofeng Yin, Jiaxin Ge, Zora~Zhiruo Wang, Chenyang Wang, Xiuyu Li, Michael~J. Black, Trevor Darrell, Angjoo Kanazawa, and Haiwen Feng.
\newblock {Vision-as-Inverse-Graphics Agent via Interleaved Multimodal Reasoning}.
\newblock \emph{arXiv preprint arXiv:2601.11109}, 2026.

\bibitem[Yu et~al.(2025)Yu, Jia, Chen, Yang, Li, Su, Li, Li, Liang, Zhu, Liu, and Huang]{metascenes2025}
Huangyue Yu, Baoxiong Jia, Yixin Chen, Yandan Yang, Puhao Li, Rongpeng Su, Jiaxin Li, Qing Li, Wei Liang, Song-Chun Zhu, Tengyu Liu, and Siyuan Huang.
\newblock {METASCENES: Towards Automated Replica Creation for Real-world 3D Scans}.
\newblock In \emph{Proceedings of the IEEE/CVF Conference on Computer Vision and Pattern Recognition (CVPR)}, pages 1667--1679, 2025.

\bibitem[Zadaianchuk et~al.(2026)Zadaianchuk, Barcellona, Schuenemann, Gumbsch, Wang, Irshad, Despinoy, Aljundi, Gavves, and Zakharov]{zadaianchuk2026recgen}
Andrii Zadaianchuk, Leonardo Barcellona, Lennard Schuenemann, Christian Gumbsch, Zehao Wang, Muhammad~Zubair Irshad, Fabien Despinoy, Rahaf Aljundi, Stratis Gavves, and Sergey Zakharov.
\newblock {Reconstruction by Generation: 3D Multi-Object Scene Reconstruction from Sparse Observations}.
\newblock In \emph{European Conference on Computer Vision}, pages 498--519. Springer, 2026.

\bibitem[Zhang et~al.(2026{\natexlab{a}})Zhang, Wang, Yang, Shi, Zhou, Zhang, and Wang]{zhang2026usdcraftv2}
Chuanrui Zhang, Duomin Wang, Zaijia Yang, Lu Shi, Daquan Zhou, Ruihua Zhang, and Ziwei Wang.
\newblock {USDCraft v2: Self-Improving Physics-Typed Programmatic Modeling of Everyday Objects for Simulation}.
\newblock \emph{arXiv preprint arXiv:2612.03411}, 2026{\natexlab{a}}.

\bibitem[Zhang et~al.(2026{\natexlab{b}})Zhang, Yang, Wang, Shi, Zhou, Zhang, and Wang]{zhang2026usdcraft}
Chuanrui Zhang, Zaijia Yang, Duomin Wang, Lu Shi, Daquan Zhou, Ruihua Zhang, and Ziwei Wang.
\newblock {USDCraft: Geometrically Grounded Programmatic Modeling of Articulated 3D Assets for Simulation}.
\newblock \emph{arXiv preprint arXiv:2610.11322}, 2026{\natexlab{b}}.

\bibitem[Zhang et~al.(2024)Zhang, Wang, Zhang, Qiu, Pang, Jiang, Yang, Xu, and Yu]{zhang2024clay}
Longwen Zhang, Ziyu Wang, Qixuan Zhang, Qiwei Qiu, Anqi Pang, Haoran Jiang, Wei Yang, Lan Xu, and Jingyi Yu.
\newblock {CLAY: A Controllable Large-scale Generative Model for Creating High-quality 3D Assets}.
\newblock \emph{arXiv preprint arXiv:2406.13897}, 2024.

\bibitem[Zhang et~al.(2026{\natexlab{c}})Zhang, Chen, Zhang, Li, Zhu, Gao, Hu, Yu, Huang, and Li]{scenewright2026}
Yuning Zhang, Haotian Chen, Yangmiao Zhang, Tiexin Li, Yuanbin Zhu, Xiaosong Gao, Binxuan Hu, Linxi Yu, Weikai Huang, and Xinke Li.
\newblock {SceneWright: Benchmarking Coding Agents on Multi-View Procedural 3D Modeling of Outdoor Scenes}.
\newblock \emph{arXiv preprint arXiv:2611.40692}, 2026{\natexlab{c}}.

\bibitem[Zhao et~al.(2025)Zhao, Lai, Lin, Zhao, Liu, Yang, Feng, Yang, Zhang, Yang, Shi, Liu, Wu, Lian, Yang, Tang, He, Wang, Liu, Zuo, Chen, Lei, Weng, Xu, Zhu, Liu, Xu, Hu, Huang, Wang, Zhang, Chen, Dong, Jia, Cai, Yu, Tang, Zhang, Ye, He, Wu, Zhang, Tan, Xiao, Tao, Zhu, Xue, Liu, Zhao, Wu, Hu, Qin, Peng, Li, Chen, Zhang, Niu, Wang, Wang, Kuang, Fan, Zheng, Zhuang, He, Liu, Yang, Wang, Liu, Jiang, Huang, and Guo]{zhao2025hunyuan3d}
Zibo Zhao, Zeqiang Lai, Qingxiang Lin, Yunfei Zhao, Haolin Liu, Shuhui Yang, Yifei Feng, Mingxin Yang, Sheng Zhang, Xianghui Yang, Huiwen Shi, Sicong Liu, Junta Wu, Yihang Lian, Fan Yang, Ruining Tang, Zebin He, Xinzhou Wang, Jian Liu, Xuhui Zuo, Zhuo Chen, Biwen Lei, Haohan Weng, Jing Xu, Yiling Zhu, Xinhai Liu, Lixin Xu, Changrong Hu, Tianyu Huang, Lifu Wang, Jihong Zhang, Meng Chen, Liang Dong, Yiwen Jia, Yulin Cai, Jiaao Yu, Yixuan Tang, Hao Zhang, Zheng Ye, Peng He, Runzhou Wu, Chao Zhang, Yonghao Tan, Jie Xiao, Yangyu Tao, Jianchen Zhu, Jinbao Xue, Kai Liu, Chongqing Zhao, Xinming Wu, Zhichao Hu, Lei Qin, Jianbing Peng, Zhan Li, Minghui Chen, Xipeng Zhang, Lin Niu, Paige Wang, Yingkai Wang, Haozhao Kuang, Zhongyi Fan, Xu Zheng, Weihao Zhuang, YingPing He, Tian Liu, Yong Yang, Di Wang, Yuhong Liu, Jie Jiang, Jingwei Huang, and Chunchao Guo.
\newblock {Hunyuan3D 2.0: Scaling Diffusion Models for High Resolution Textured 3D Assets Generation}.
\newblock \emph{arXiv preprint arXiv:2501.12202}, 2025.

\bibitem[Zhong et~al.(2025)Zhong, Cao, Jin, Li, Cai, Lin, Wang, Lyu, Wang, Xu, Dai, and Pang]{zhong2025internscenes}
Weipeng Zhong, Peizhou Cao, Yichen Jin, Luo Li, Wenzhe Cai, Jingli Lin, Hanqing Wang, Zhaoyang Lyu, Tai Wang, Xudong Xu, Bo Dai, and Jiangmiao Pang.
\newblock {InternScenes: A Large-scale Simulatable Indoor Scene Dataset with Realistic Layouts}.
\newblock In \emph{Advances in Neural Information Processing Systems}, 2025.
\newblock Datasets and Benchmarks Track.

\bibitem[Zhu et~al.(2026)Zhu, Zhao, Chen, Liu, Zhu, Jiang, and Zhang]{FGO-SLAM++}
Fan Zhu, Yifan Zhao, Ziyu Chen, Peichen Liu, Hui Zhu, Chunmao Jiang, and Juyong Zhang.
\newblock {FGO-SLAM++: Real-Time Geometry-Aware Gaussian SLAM With Continuous Opacity Field}.
\newblock \emph{IEEE Transactions on Visualization and Computer Graphics}, 32\penalty0 (9):\penalty0 7982--7997, 2026.

\bibitem[Zhu et~al.(2022)Zhu, Peng, Larsson, Xu, Bao, Cui, Oswald, and Pollefeys]{zhu2022nice}
Zihan Zhu, Songyou Peng, Viktor Larsson, Weiwei Xu, Hujun Bao, Zhaopeng Cui, Martin~R. Oswald, and Marc Pollefeys.
\newblock {NICE-SLAM: Neural Implicit Scalable Encoding for SLAM}.
\newblock In \emph{Proceedings of the IEEE/CVF Conference on Computer Vision and Pattern Recognition (CVPR)}, pages 12776--12786, 2022.

\end{thebibliography}
}
\end{document}